\documentclass[10pt,twocolumn,letterpaper]{article}
\pdfoutput=1
\PassOptionsToPackage{table}{xcolor}
\usepackage[pagenumbers]{cvpr}

\usepackage{caption}
\usepackage{tabularx}
\usepackage{colortbl}
\usepackage{url}
\usepackage{placeins}

\renewcommand{\paragraph}[1]{\par\noindent\textbf{#1}\hspace{0.5em}\ignorespaces}
\definecolor{cvprblue}{rgb}{0.21,0.49,0.74}
\usepackage[pagebackref,breaklinks,colorlinks,allcolors=cvprblue]{hyperref}
\hypersetup{pdftitle={ReCast: Customizing and Recasting Subjects on the Fly in Streaming Video Generation}}

\title{ReCast: Customizing and Recasting Subjects on the Fly\\in Streaming Video Generation}
\author{%
Wenchuan Wang$^{1}$ \quad Shaojin Wu$^{3}$ \quad Mengqi Huang$^{1}$ \quad Zhongwei Zhang$^{1}$\\
Xiaoxiao Sheng$^{2}$ \quad Tianyu Huang$^{2}$ \quad Keyu Tu$^{1}$ \quad Zhendong Mao$^{1}$\thanks{Corresponding author.}\\
$^{1}$University of Science and Technology of China \quad $^{2}$Huawei Inc. \quad $^{3}$Independent Researcher\\
Project page: \url{https://wenc-k.github.io/ReCast-page/}
}

\begin{document}
\maketitle
\begin{abstract}
Reference-guided subject switching replaces the subject of a causal streaming video when a new reference image arrives during generation.
A successful switch must replace the subject, preserve the scene, and continue the video.
However, changing the subject makes \textbf{the cached history partially incompatible with the new reference, while that same history remains essential for scene and temporal continuity.}
Retaining or recaching it thus keeps the previous subject, whereas discarding it loses the scene.
We show that the outcome depends not on how much history is removed but on which part, and that the generator's reference attention carries cues to subject locations.
We therefore present \textbf{ReCast}, which keeps the causal backbone frozen and trains only lightweight components.
Few-Step Conditioning Alignment and reference-conditioned Distribution Matching Distillation calibrate a pretrained reference branch to the few-step backbone.
Role Memory reads a location map of each subject from the attention scores with a small head, and Memory-Guided History Routing withholds the previous subject's tokens from subsequent chunks after a reference update.
We also introduce SwitchBench, a benchmark for subject switching.
Among subject-to-video models of its scale, ReCast attains leading subject fidelity at over $10\times$ lower latency.
On SwitchBench, it switches the subject in 87.2\% and 83.4\% of the cases on two backbones, against at most 11.3\% for retaining or recaching, with less than one fifth of the context distortion of discarding it.
\end{abstract}

\section{Introduction}
\label{sec:intro}
\begin{figure}[t]
\centering
\includegraphics[width=\linewidth]{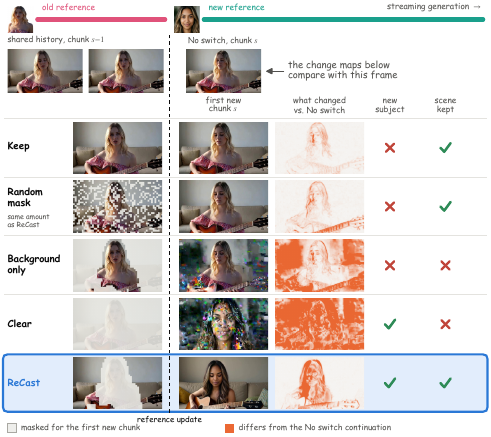}
\caption{\textbf{Masking different parts of the history at a reference update.}
All rows share the history up to chunk $s{-}1$ and the reference update before chunk $s$, and differ only in which history tokens chunk $s$ may attend to (masked tokens washed out).
Keep masks nothing; Random mask covers as many tokens as ReCast at random positions; Background only masks all but the old subject; Clear masks everything.
Each row shows the masked history, chunk $s$, and where chunk $s$ differs from the No switch continuation (top).
Rows that leave the old subject visible do not switch, and rows that mask the background lose the scene; ReCast masks only the old subject and achieves both, as in \cref{tab:switch_fixed,tab:ablation_results}(c).}
\label{fig:motivation}
\end{figure}
Building on video diffusion models~\citep{ho2022video, singer2022make, hong2022cogvideo, guo2023animatediff, blattmann2023stable, wu2023tune, wang2023modelscope}, recent causal video generators~\citep{yin2025causvid, huang2025selfforcing, yang2025longlive, zhu2026causal} are turning video synthesis from an offline process into an interactive streaming experience, where users can modify generation conditions while a video is being produced.
Beyond changing textual instructions or motion controls, a natural form of interaction is to update \emph{who} or \emph{what} appears in the scene by providing new visual references, i.e., \emph{reference-guided subject switching}.
It lets a creator recast a character or change an outfit in an ongoing stream without restarting the video or rebuilding its scene.
A successful switch meets three requirements at once: it \emph{replaces} the subject with the one in the new reference, \emph{preserves} the surrounding scene, and \emph{continues} the video across the switch.
The key challenge therefore lies in reconciling the newly specified subject with a causal history that entangles scene-level context with the appearance of the previous subject.

Existing methods provide complementary foundations for this interaction, yet neither directly addresses the challenge posed by dynamic reference updates in causal generation.
Subject-to-video (S2V) models~\citep{jiang2024videobooth,wei2024dreamvideo,wang2025dualreal} such as VACE and Phantom achieve strong appearance fidelity for a given set of visual references, but assume that these references remain fixed throughout generation~\citep{jiang2025vace,liu2025phantom}.
Causal streaming systems, on the other hand, enable condition updates during generation; LongLive, for example, supports prompt changes by recomputing historical key/value (KV) states under updated text~\citep{yang2025longlive}.
However, subject switching fundamentally differs from such condition updates: changing the visual subject \textbf{makes the accumulated history partially incompatible with the new reference, while that same history remains essential for preserving scene and temporal continuity.}
Consequently, dynamic reference updates pose a unique history-management challenge: the generator must resolve subject-specific conflicts in its causal history without sacrificing the scene and temporal continuity carried by that same accumulated history.

History-management mechanisms developed for existing causal streaming systems do not directly transfer to reference-guided subject switching.
On the same reference-conditioned causal generator, retaining the historical KV cache or recaching it under the updated text leaves the previous subject in place, whereas discarding the cache as FashionChameleon does for garment swapping~\citep{song2026fashionchameleon}, even when the last frame is kept as a reference, only partly adopts the new subject and loses the scene and breaks the motion at the switch (\cref{tab:switch_fixed}).
What decides the outcome is not how much history is removed but which part: removing equally many tokens at random positions, or the entire background, almost never switches the subject, whereas removing only the tokens of the previous subject switches it and keeps the scene (\cref{fig:motivation}, \cref{tab:ablation_results}(b, c)).
Resolving the conflict therefore calls for history management that explicitly differentiates the subject-specific tokens from the purely contextual ones throughout the entire accumulated causal history.

Our key idea is that the generator's own attention carries cues to where each subject lies in its history.
Because references enter the sequence as tokens, every video token attends to them, and the resulting attention scores indicate which tokens depict which reference.
Instead of treating accumulated history as an undifferentiated context, we read this association out as chunks are generated, so that when a reference is replaced, the tokens of the previous subject can be withheld from the following chunks while the remaining history carries the scene across the switch.

Technically, we introduce \textbf{ReCast}, a framework for reference-guided subject switching in causal streaming video generation that keeps the causal backbone frozen and trains only lightweight components.
ReCast first establishes causal reference conditioning through \textbf{Few-Step Conditioning Alignment (FCA)} followed by reference-conditioned Distribution Matching Distillation (DMD), which calibrate a pretrained reference branch to the few-step backbone.
\textbf{Role Memory} then stores with every cached chunk a location map of each reference's subject, read from the frozen generator's attention scores by a small head.
When a reference update occurs, \textbf{Memory-Guided History Routing (MHR)} routes the tokens of the previous subject out of the history that the following chunks attend to, so that they render the new subject in the previous scene.
Our three main contributions can be briefly summarized as follows:
\begin{itemize}
    \item \textbf{A lightweight S2V pipeline for causal generators.} FCA and DMD train only the reference branch, for 100 steps each. Among S2V models of the same 1.3B scale, our Causal Forcing variant attains leading subject fidelity on OpenS2V-Eval at more than $10\times$ lower latency.
    \item \textbf{A lightweight switching module.} Role Memory and MHR add a 2.46M-parameter head and about 2\% to the per-chunk generation time. ReCast switches the subject in 87.2\% and 83.4\% of the cases on its two variants, against at most 11.3\% when the history is kept or recached, with less than one fifth of the context distortion caused by clearing the entire cached history.
    \item \textbf{SwitchBench}, a benchmark of 162 cases over five subject categories and three switching positions, whose shared-prefix protocol scores the three requirements above.
\end{itemize}

\begin{figure*}[t]
\centering
\includegraphics[width=\linewidth]{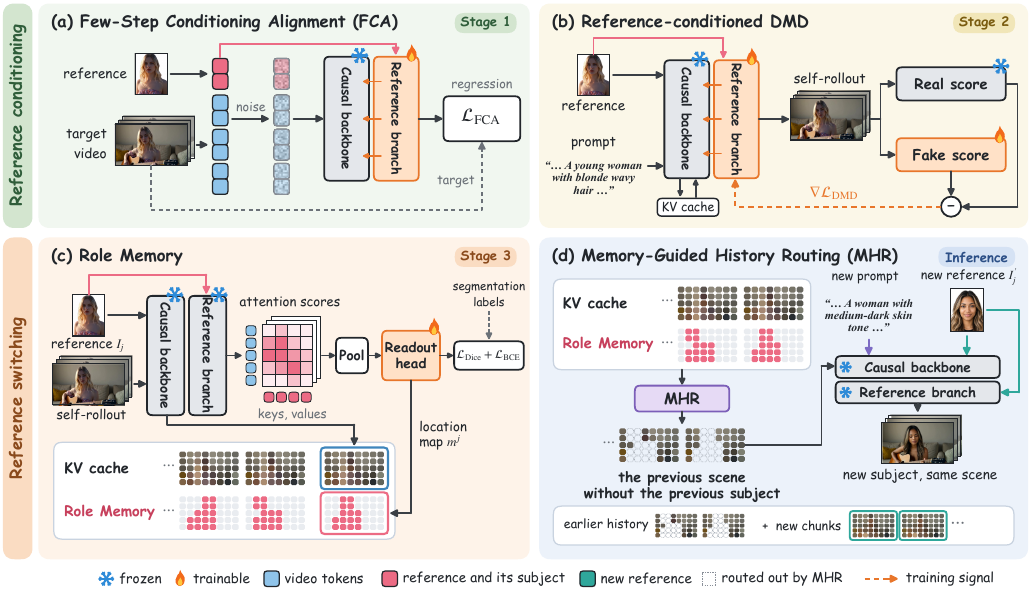}
\caption{\textbf{Overview of ReCast.}
\textbf{Reference conditioning (top)} trains a reference branch on a frozen causal backbone in two stages.
(a) \textbf{FCA}: a reference and the video that the teacher, VACE-14B, synthesizes for it form one token sequence, which is noised and fed to the generator.
The branch, which also sees the clean reference, is first trained by regression toward this video.
(b) \textbf{Reference-conditioned DMD}: the generator then rolls out a video from a reference and a prompt, and the gap between the real score of the same frozen teacher and an online fake score on this rollout updates the branch.
\textbf{Reference switching (bottom)} keeps the resulting generator frozen.
(c) \textbf{Role Memory}: for every generated chunk, a lightweight readout head maps the pooled attention scores between video tokens and reference $I_j$ to a location map $m^{j}$ of its subject, which is stored with the chunk's keys and values.
Segmentation labels supervise the head during training only.
(d) \textbf{MHR}: when $I_j$ is replaced by $I_j'$, the tokens marked in Role Memory are routed out of the history that the following chunks attend to.
The new chunk renders the new subject in the previous scene, and the history is kept with the marked tokens hidden.}
\label{fig:pipeline}
\end{figure*}
\section{Related Work}
\label{sec:related}
\paragraph{Customized video generation.}
Customized video generation synthesizes videos of subjects given by reference images~\citep{jiang2024videobooth,wei2024dreamvideo,wang2025dualreal,huang2025videomage}.
Existing methods bind prompt entities to references~\citep{liang2025movieweaver,chen2025videoalchemist}, align textual and visual conditions~\citep{liu2025phantom,fei2025skyreelsa2,hu2025hunyuancustom,li2026bindweave,jiang2025vace}, compose multiple subjects~\citep{huang2025conceptmaster,deng2025magref,deng2025cinema,hu2025polyvivid,ling2026mofu}, or preserve human identity~\citep{yuan2025identity,chen2026human}, and OpenS2V-Nexus~\citep{yuan2026opens2v} benchmarks the task at scale.
These methods fix the references for an entire offline clip, whereas ReCast updates them during causal generation.

\paragraph{Causal streaming generation.}
Causal generators synthesize video chunk by chunk, attending to the cached keys and values of earlier chunks~\citep{yin2025causvid,huang2025selfforcing,cui2025selfforcingpp,zhu2026causal,lin2025aapt,lu2025rewardforcing,kodaira2026streamdit,feng2026streamdiffusionv2}.
For long rollouts, they retain the history as attention sinks, a rolling window, a compressed cache, or a retrievable memory~\citep{yang2025longlive,liu2025rollingforcing,yi2026deepforcing,sun2025worldplay,yi2026worldkv}.
During a rollout, they switch prompts by recaching the history~\citep{yang2025longlive,yang2026anchorforcing,chen2026groundedforcing} and follow motion, action, audio, or editing controls~\citep{shin2026motionstream,he2025matrixgame2,huang2026liveavatar,sun2026streamavatar,chern2025livetalk,shen2025soulxflashtalk,song2026interactiveavatar,meng2026echotorrent,zhang2026vidus1,zhang2026vidus2}.
When used, reference images stay fixed throughout the rollout~\citep{ok2026customforcing,sun2026streamavatar,fosdick2026vace}, and none of these methods records which cached tokens depict a given subject.

\paragraph{Streaming video editing and reference updates.}
Streaming editors causally transform a source video~\citep{liang2025streamv2v,zhao2026sanastreaming,jiao2026streamedit,wang2026liveedit,xiao2026joyai,hu2026sveet,li2025egoedit,salehi2026rfdm}, some conditioned on reference images for editing, stylization, or identity swapping~\citep{zhou2026editstream,lyu2026rtrdit,zhang2026uniswap}, but their source frames fix the layout and motion, whereas ReCast has no source video.
Closest to our setting, FashionChameleon~\citep{song2026fashionchameleon} swaps garments during streaming human video generation by discarding the cached history and taking the last frame as a reference.
ReCast instead locates the replaced subject in its own history from the generator's attention scores and removes only that subject's tokens, so the following chunks see the previous scene without the previous subject.
The concurrent ReferStream~\citep{xu2026referstream} inserts new subjects, whereas ReCast replaces an existing one.

\section{Method}
\label{sec:method}
\subsection{Overview}
We introduce \textbf{ReCast}, which equips a pretrained causal video generator with reference conditioning and reference updates during streaming generation while preserving its temporal continuity.
We train ReCast in three stages, each starting from the result of the previous one, and keep the causal backbone frozen throughout.
First, \textbf{Few-Step Conditioning Alignment (FCA)} recalibrates a pretrained reference branch to the backbone by regression toward videos that a teacher synthesizes for the given references and prompts.
Second, reference-conditioned Distribution Matching Distillation (DMD) adapts the aligned branch on the generator's own rollouts, matching their distribution to that of the same teacher (\cref{sec:causal_condition_adaptation}).
When a reference is replaced during generation, however, the cached history still depicts the previous subject, and the next chunk reproduces what it sees there.
Third, we therefore freeze the resulting generator and train a lightweight head that reads, from its attention scores, which cached history tokens belong to the subject of each reference.
We call this record \textbf{Role Memory} (\cref{sec:slot_memory}).
At each reference update, \textbf{Memory-Guided History Routing (MHR)} uses Role Memory to route the replaced subject's cached tokens out of the history that the following chunks attend to, so that these chunks see the previous scene without the previous subject (\cref{sec:mhr}).

\subsection{Reference Conditioning for a Causal Generator}
\label{sec:causal_condition_adaptation}
VACE~\citep{jiang2025vace} injects references into a bidirectional video model by training a reference branch on a frozen backbone.
We adopt this design for a causal backbone that samples in a few steps~\citep{yang2025longlive,zhu2026causal}: the backbone stays frozen, which leaves its distilled sampler intact, and we train only the reference branch, initialized from that of VACE-1.3B.
We refer to the backbone together with its reference branch as the generator.
This branch was trained for a multistep bidirectional model, so two problems remain: its injection must be recalibrated to a backbone that runs at a few noise levels under causal attention, and the generator must behave as a streaming sampler when rolled out on its own history.
We solve them in two stages that share one teacher, VACE-14B: FCA regresses toward its samples, and DMD then matches its distribution.
Both stages thus target one distribution, so DMD continues directly from the result of FCA.

Given a text prompt $y$ and reference images $\{I_j\}_{j=1}^{N_r}$, we encode each reference image independently into a single latent frame and prepend the resulting reference latents $r$ to the target video latents $x$ along the temporal dimension, forming $z=[r;x]$.
The backbone, which we call the main branch, takes the noised sequence $z$.
The reference branch takes only the clean reference latents $r$, with no target tokens, and injects their projected features into each layer of the backbone.
After denoising, only the target latents are decoded into the output video.

\paragraph{Few-Step Conditioning Alignment (FCA).}
Recalibration is a correspondence problem: the branch must learn which content each reference determines in the backbone's feature space.
A sample of the teacher that depicts the given references supervises this correspondence directly.
We therefore take only references and prompts from the high-quality subset of OpenS2V~\citep{yuan2026opens2v}, and VACE-14B synthesizes the video for each set.
We train the branch by regression toward these videos under the backbone's own noise schedule and attention mask.
During training, we partition the target latents $x$ into chunks of three consecutive latent frames.
In the main branch, target tokens can attend to all reference tokens and to target tokens in their current and preceding chunks, whereas reference tokens attend only to one another.
This preserves bidirectional attention within each chunk while excluding information from future chunks.
For the clean sequence $z=[r;x]$, we sample Gaussian noise $\epsilon$ and construct the noisy input by linear interpolation, as in flow matching~\citep{lipman2023flow,liu2023flow}:
\begin{equation}
z_{\sigma}=(1-\sigma)z+\sigma\epsilon, \qquad
\epsilon \sim \mathcal{N}(\mathbf{0},\mathbf{I}),
\label{eq:cfm_noising}
\end{equation}
where each target chunk draws its own noise level $\sigma$ from the backbone's denoising levels, and the reference tokens share the level of the first chunk.
Let $\theta$ and $\phi$ denote the parameters of the main and reference branches, respectively, and $v_{\theta,\phi}$ the resulting velocity predictor.
The velocity prediction and its regression target are:
\begin{equation}
\hat{v}=v_{\theta,\phi}(z_{\sigma};\sigma,y,r),
\qquad
v^{*}=\epsilon-z.
\label{eq:cfm_velocity}
\end{equation}
Consistent with the conditioning design of VACE~\citep{jiang2025vace}, we also supervise the predictions of the noised reference tokens with a reference loss.
The parameters $\phi$ are optimized as:
\begin{equation}
\mathcal{L}_{\mathrm{FCA}}
=
\mathbb{E}_{z,\epsilon,\sigma}
\left[
\left\|\hat{v}_x-v_x^{*}\right\|_2^2
+
\lambda_{\mathrm{ref}}
\left\|\hat{v}_r-v_r^{*}\right\|_2^2
\right],
\label{eq:cfm_objective}
\end{equation}
where the subscripts $x$ and $r$ denote the target and reference tokens and $\lambda_{\mathrm{ref}}$ weights the reference loss.
As a pointwise objective, it supervises what the reference determines, chiefly subject appearance, and leaves what it does not, such as motion, to the subsequent DMD stage.

\paragraph{Reference-Conditioned DMD.}
With the injection aligned, what remains is the generator's behavior as a streaming sampler: it must produce coherent motion and stay faithful to the reference while conditioning on its own history.
This behavior is a property of the output distribution rather than of individual videos, so we adapt the reference branch with DMD~\citep{yin2024improved}, the objective by which the backbone itself was distilled.
The adaptation runs on autoregressive rollouts of the generator~\citep{huang2025selfforcing} that follow the denoising schedule and cache policy used at inference.
This stage requires no videos: the rollouts are generated from references and prompts alone, taken from a part of the same OpenS2V subset that FCA does not use.
Given a rollout $\hat{z}$ with generated video latents $\hat{x}_{\phi}$, we sample a noise level $\sigma$ and perturb the full sequence using \cref{eq:cfm_noising}, sharing the same $\sigma$ across all frames.
Alongside the teacher VACE-14B, DMD uses a fake score model, which is initialized from the bidirectional Wan 1.3B model~\citep{wan2025wan} and trained online on the same rollouts.
Let $c=(y,r)$ denote the text and reference condition.
DMD matches the distribution of these rollouts to that of the teacher through the difference between the denoising predictions of the two models on the target tokens, $\Delta_{\sigma}=\bigl[\epsilon_{\mathrm{real}}(\hat{z}_{\sigma},\sigma,c)-\epsilon_{\mathrm{fake}}(\hat{z}_{\sigma},\sigma,c)\bigr]_x$:
\begin{equation}
\nabla_{\phi}\mathcal{L}_{\mathrm{DMD}}
=
\mathbb{E}_{\hat{z},\,\sigma}
\bigl[
w(\sigma)\,\Delta_{\sigma}\,\nabla_{\phi}\hat{x}_{\phi}
\bigr].
\label{eq:dmd}
\end{equation}
Here, $[\cdot]_x$ keeps the target tokens, as the subscript $x$ in \cref{eq:cfm_objective}, and $w(\sigma)$ denotes the DMD weighting.
To preserve reference sensitivity, we apply reference guidance alongside standard text classifier-free guidance~\citep{ho2021classifier} to $\epsilon_{\mathrm{real}}$ only.
Each stage runs for only 100 steps, and training both stages for both variants takes fewer than 30 H800 GPU-hours in total.
\Cref{tab:ablation_results}(a) compares each stage alone with both in sequence.

\begin{figure*}[t]
\centering
\includegraphics[height=2.44in]{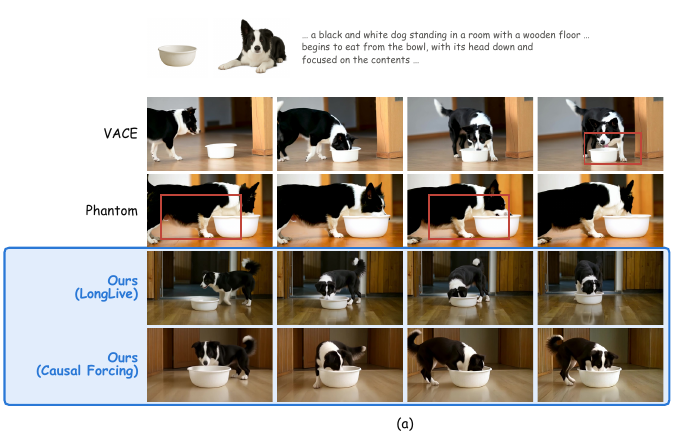}\hfill
\includegraphics[height=2.44in]{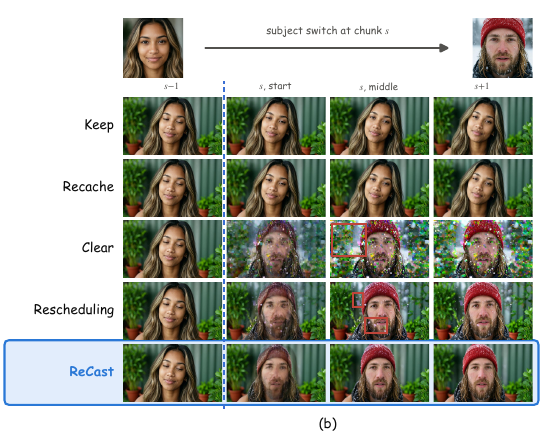}
\caption{\textbf{Qualitative comparison of S2V generation and subject switching.}
(a) S2V generation from separate dog and bowl references by VACE, Phantom, and our two variants.
(b) Subject switching on our Causal Forcing variant, with the reference updated at chunk $s$ (dashed line).
Keep and Recache retain the old subject, Clear adopts the new one but corrupts the scene with block artifacts, Rescheduling switches but leaves colored specks, and ReCast renders the new subject in the previous scene.
Random mask is omitted as its frames nearly match those of Keep.
References are shown above each panel, with a prompt excerpt in (a); red boxes mark baseline artifacts.}
\label{fig:qual_main}
\label{fig:qual_s2v}
\label{fig:qual_switch}
\end{figure*}

\subsection{Role Memory}
\label{sec:slot_memory}
A causal generator produces each chunk by attending to keys and values cached from earlier chunks.
After a reference update, the first new chunk still attends to history depicting the previous subject, and \textit{what this chunk sees in the history decides which subject it renders}.
Keeping this history reproduces the previous subject, and discarding it loses the scene.
To preserve scene context during a reference update, we therefore identify the history tokens associated with the subject being replaced.
For every cached video token $u$ and reference $I_j$, Role Memory stores a value $m_u^{j}\in[0,1]$ that estimates the probability that $u$ belongs to the subject of $I_j$.
The values over all video tokens of one chunk together form its location map $m^{j}$.

\paragraph{Reference attention features.}
The generator's own attention already carries cues to these associations.
Because references enter the sequence as tokens (\cref{sec:causal_condition_adaptation}), each video token attends to them through self-attention, and the resulting scores indicate its correspondence to each reference (\cref{fig:pipeline}(c)).
After denoising a chunk, the generator caches its keys and values in a single forward pass on the clean chunk, and we extract attention scores from this same pass.
In head $h\in\{1,\dots,H\}$ of block $l$, let $q_u^{l,h}$ denote the query of video token $u$ and $\kappa_p^{l,h}$ the key of reference token $p$, both of dimension $d$.
The corresponding attention logit is $a_{u,p}^{l,h}=\langle q_u^{l,h},\kappa_p^{l,h}\rangle/\sqrt{d}$.
For reference $I_j$ with token set $\mathcal R_j$, we assemble these logits over a set $\mathcal S$ of backbone blocks into $A_u^{j}\in\mathbb R^{|\mathcal S|H\times|\mathcal R_j|}$, with rows indexing the heads of blocks in $\mathcal S$ and columns indexing reference tokens, and pool each row over reference tokens:
\begin{equation}
    f_u^{j} = \rho\bigl(A_u^{j}\bigr)\in\mathbb R^{3|\mathcal S|H},
    \label{eq:refattn_feat}
\end{equation}
where $\rho$ summarizes the logits across reference tokens by computing the maximum, mean, and logsumexp of each row.
$\mathcal S$ contains five evenly spaced backbone blocks with $H=12$ heads each, so $f_u^{j}$ has 180 dimensions.

\paragraph{Readout head.}
Since attention heads and blocks differ in their responses to the subject, a lightweight readout head $g_\psi$ fuses their features into a single location map:
\begin{equation}
    m^{j} = \operatorname{sigmoid}\bigl(g_\psi(f^{j})\bigr),\qquad g_\psi:\mathbb R^{N\times 3|\mathcal S|H}\to\mathbb R^{N},
    \label{eq:role_map}
\end{equation}
where $f^{j}$ contains the features $f_u^{j}$ of the chunk's $N$ video tokens arranged on its spatiotemporal token grid.
The head $g_\psi$ has 2.46M parameters, less than 0.2\% of the 1.3B backbone, and comprises a linear projection, two residual blocks (each containing a $3\times3\times3$ depthwise convolution over the grid followed by an MLP), and a linear output layer.
We share the head across references, apply it once per reference, and store the resulting maps with the cached chunk.
\Cref{tab:ablation_results}(b) compares this learned fusion with an average of the standardized logsumexp scores over all 60 heads of the five blocks with equal weights.

\paragraph{Training.}
We optimize only $\psi$, keeping the backbone and reference branch frozen.
We train the head on rollouts of the generator obtained in \cref{sec:causal_condition_adaptation}, extracting attention features with the same procedure used at inference.
We automatically generate token labels $\bar m^{j}$ by segmenting subjects in decoded rollouts with Grounding DINO~\citep{liu2024grounding} and SAM2~\citep{ravi2024sam2}, then assigning each segment to its reference using DINO feature similarity.
We train the head to minimize $\mathcal L_{\mathrm{Dice}}(m^{j}, \bar m^{j}) + \mathcal L_{\mathrm{BCE}}(m^{j}, \bar m^{j})$.
The segmentation models are used only to generate these labels, and inference requires no decoding and no external model.
Training only these 2.46M parameters takes about 6 H800 GPU-hours.

\begin{table*}[t]
\centering
\fontsize{8}{10}\selectfont
\setlength{\tabcolsep}{1pt}
\renewcommand{\arraystretch}{1.18}
\definecolor{oursrow}{RGB}{226,237,252}
\newcommand{\metrichead}[1]{{\fontsize{7}{8}\selectfont\bfseries #1}}
\definecolor{refgray}{RGB}{85,85,85}
\caption[S2V generation results.]{\textbf{S2V generation results.}
Results on OpenS2V-Eval, with latency in seconds per frame on a single NVIDIA H800 GPU. Among the 1.3B models, our Causal Forcing variant achieves the best subject fidelity, aesthetics, and motion smoothness, and both variants run at substantially lower latency.
\textbf{Bold} and \underline{underlined} values denote the \textbf{best} and \underline{second}-best results within each scale group.}
\label{tab:main_results}
\label{tab:s2v_results}
\begin{tabularx}{\linewidth}{@{}l>{\hsize=0.9188\hsize\centering\arraybackslash}X>{\hsize=1.0508\hsize\centering\arraybackslash}X>{\hsize=0.7347\hsize\centering\arraybackslash}X>{\hsize=0.7347\hsize\centering\arraybackslash}X>{\hsize=1.6266\hsize\centering\arraybackslash}X>{\hsize=0.8606\hsize\centering\arraybackslash}X>{\hsize=0.8994\hsize\centering\arraybackslash}X>{\hsize=1.1811\hsize\centering\arraybackslash}X>{\hsize=1.2200\hsize\centering\arraybackslash}X>{\hsize=0.7732\hsize\centering\arraybackslash}X@{}}
\toprule
& & \multicolumn{1}{c}{\textbf{Aesthetics}} &
\multicolumn{2}{c}{\textbf{Motion}} &
\multicolumn{1}{c}{\textbf{Text Alignment}} &
\multicolumn{5}{c}{\textbf{Subject Fidelity}} \\
\cmidrule(lr){3-3}\cmidrule(lr){4-5}\cmidrule(lr){6-6}\cmidrule(lr){7-11}
\textbf{Method} & \metrichead{Latency\,$\downarrow$} & \metrichead{AES\,$\uparrow$} & \metrichead{MS\,$\uparrow$} &
\metrichead{MA\,$\uparrow$} & \metrichead{GME\,$\uparrow$} &
\metrichead{CLIP-I\,$\uparrow$} & \metrichead{DINO-I\,$\uparrow$} &
\metrichead{CLIP-I-Seg\,$\uparrow$} & \metrichead{DINO-I-Seg\,$\uparrow$} &
\metrichead{Nexus\,$\uparrow$} \\
\midrule
\multicolumn{11}{@{}l}{\textit{Larger-scale reference (14B)}} \\
\textcolor{refgray}{MAGREF} & \textcolor{refgray}{\underline{6.055}} & \textcolor{refgray}{\underline{0.4562}} & \textcolor{refgray}{0.9473} & \textcolor{refgray}{0.1481} & \textcolor{refgray}{\underline{0.6943}} & \textcolor{refgray}{0.6675} & \textcolor{refgray}{0.3937} & \textcolor{refgray}{0.6930} & \textcolor{refgray}{0.4706} & \textcolor{refgray}{0.4300} \\
\textcolor{refgray}{VACE-14B} & \textcolor{refgray}{13.546} & \textcolor{refgray}{0.4354} & \textcolor{refgray}{\underline{0.9634}} & \textcolor{refgray}{\underline{0.1958}} & \textcolor{refgray}{0.6918} & \textcolor{refgray}{\underline{0.6823}} & \textcolor{refgray}{\underline{0.4418}} & \textcolor{refgray}{\underline{0.7007}} & \textcolor{refgray}{\textbf{0.5103}} & \textcolor{refgray}{\underline{0.4405}} \\
\textcolor{refgray}{Phantom-14B} & \textcolor{refgray}{9.720} & \textcolor{refgray}{\textbf{0.4751}} & \textcolor{refgray}{\textbf{0.9646}} & \textcolor{refgray}{0.1845} & \textcolor{refgray}{\textbf{0.7000}} & \textcolor{refgray}{0.6549} & \textcolor{refgray}{0.4040} & \textcolor{refgray}{0.6745} & \textcolor{refgray}{0.4533} & \textcolor{refgray}{0.4062} \\
\textcolor{refgray}{SkyReels-A2} & \textcolor{refgray}{\textbf{2.419}} & \textcolor{refgray}{0.4321} & \textcolor{refgray}{0.8943} & \textcolor{refgray}{\textbf{0.2612}} & \textcolor{refgray}{0.6479} & \textcolor{refgray}{\textbf{0.6960}} & \textcolor{refgray}{\textbf{0.4555}} & \textcolor{refgray}{\textbf{0.7116}} & \textcolor{refgray}{\underline{0.5043}} & \textcolor{refgray}{\textbf{0.4788}} \\
\midrule
\multicolumn{11}{@{}l}{\textit{Same scale (1.3B)}} \\
VACE & 2.096 & 0.4439 & 0.9715 & 0.1731 & \underline{0.7095} & 0.6323 & 0.4005 & 0.6540 & 0.4576 & 0.3961 \\
Phantom & 1.955 & 0.4259 & 0.9282 & 0.1709 & 0.6964 & \underline{0.6542} & \underline{0.4129} & \underline{0.6712} & \underline{0.4662} & 0.4030 \\
\midrule
\rowcolor{oursrow}\textbf{Ours (LongLive)} & \underline{0.184} & \underline{0.4575} & \underline{0.9892} & \textbf{0.4006} & \textbf{0.7277} & 0.6086 & 0.3546 & 0.6266 & 0.4038 & \underline{0.4052} \\
\rowcolor{oursrow}\textbf{Ours (Causal Forcing)} & \textbf{0.180} & \textbf{0.4667} & \textbf{0.9925} & \underline{0.3135} & 0.6937 & \textbf{0.6586} & \textbf{0.4624} & \textbf{0.6729} & \textbf{0.5086} & \textbf{0.4243} \\
\bottomrule
\end{tabularx}

\end{table*}

\subsection{Memory-Guided History Routing}
\label{sec:mhr}
MHR activates only when a reference is updated.
Suppose reference $I_j$ is replaced by $I_j'$ and the prompt is updated at chunk $s$.
Let $\mathcal H_s$ denote the set of cached video tokens visible to chunk $s$.
MHR selects the history tokens that are associated with the subject of $I_j$:
\begin{equation}
    \mathcal B_s
    =
    \mathcal D\bigl(\{u\in\mathcal H_s \mid m_u^{j}\geq\tau\}\bigr),
    \label{eq:mhr_set}
\end{equation}
where $m_u^{j}$ is the stored map value for history token $u$, $\tau$ is the subject threshold, and $\mathcal D$ dilates the token set by one token within each latent frame to cover the subject boundary.
While chunk $s$ is denoised, it attends only to $\mathcal H_s\setminus\mathcal B_s$ among the history tokens, in every block and at every denoising step.
The retained history provides the scene context for chunk $s$, while $I_j'$ and the updated prompt guide the generation of the new subject (\cref{fig:pipeline}(d)).

The forward pass that writes chunk $s$ to the cache also excludes $\mathcal B_s$, and the earlier history is kept.
Every subsequent chunk, in both denoising and caching, continues to exclude the tokens of $\mathcal B_s$ that remain in its visible history: those in recent frames leave as the window slides, and those in the initial frames that the generator always retains stay excluded.
The set $\mathcal B_s$ is fixed at the switch, and tokens of later chunks are never added to it.
From chunk $s$ onward, Role Memory computes maps for $I_j'$ likewise, so later updates follow the same procedure (supplementary \cref{app:extrapolation}).

\section{Experiments}
\label{sec:experiments}
\renewcommand{\arraystretch}{1.08}
\subsection{Experimental Setup}
\label{sec:exp_setup}
\paragraph{Benchmarks and metrics.}
We evaluate \textbf{ReCast} on S2V generation and subject switching with two variants, built on LongLive~\citep{yang2025longlive} and Causal Forcing~\citep{zhu2026causal}, respectively.
For S2V generation, we adopt OpenS2V-Eval~\citep{yuan2026opens2v} and report its metrics for aesthetics (AES), motion smoothness and amplitude (MS, MA), text alignment (GME), and subject fidelity (CLIP-I, DINO-I, their ``-Seg'' variants on segmented subject regions, and Nexus).
In the absence of an established benchmark for subject switching, we introduce \textbf{SwitchBench}, comprising 162 cases derived from 54 reference pairs across five categories.
A successful switch should replace the target subject while preserving scene context and temporal continuity.
To evaluate these properties, all strategies continue from an identical pre-switch prefix, and we assess the three chunks after the switch.
Switch Success measures the percentage of cases in which the generated subject is more similar to the new reference than to the original one, while Subject Fidelity measures the similarity of the generated subject to the new reference.
For preservation, LPIPS~\citep{zhang2018unreasonable} compares non-subject regions with the corresponding No switch continuation, and MS applies the motion smoothness metric of OpenS2V-Eval to a 12-frame clip formed by the last six frames before the switch and the first six frames after it.
AES and GME are averaged over the three post-switch chunks.
Benchmark construction and metric definitions are in supplementary \cref{app:experimental_details}.
\paragraph{Baselines.}
For S2V generation, we compare against VACE~\citep{jiang2025vace} and Phantom~\citep{liu2025phantom} at the 1.3B scale of our generator, and against MAGREF~\citep{deng2025magref}, VACE-14B~\citep{jiang2025vace}, Phantom-14B~\citep{liu2025phantom}, and SkyReels-A2~\citep{fei2025skyreelsa2} as 14B references, all using identical prompts and reference images.
For subject switching, we compare four strategies for managing the pre-switch KV cache. All four run on our generator with Role Memory disabled and receive the updated prompt and reference image. Keep retains the existing cache, Clear discards it, Recache recomputes it following LongLive~\citep{yang2025longlive}, and Rescheduling discards it and adds the last pre-switch frame as an extra reference, following FashionChameleon~\citep{song2026fashionchameleon}.
We further include two controls: No switch, which continues generation under the original conditions, and Random mask, which applies MHR to the same number of history tokens as ReCast but selects their positions randomly.

\subsection{Subject-to-Video Results}
\label{sec:main_results}
\label{sec:s2v_results}
\paragraph{Qualitative results.}
\label{sec:qualitative_results}
\Cref{fig:qual_main}(a) shows videos generated from two separate references, one for a dog and one for a bowl.
Both ReCast variants preserve the dog's black-and-white markings and the white bowl while generating the interaction specified by the text prompt.
\paragraph{Quantitative results.}
\label{sec:quantitative_results}
Among the 1.3B models in \cref{tab:s2v_results}, our Causal Forcing variant achieves the best scores in aesthetics, motion smoothness, and all five subject fidelity metrics, while our LongLive variant leads in text alignment and motion amplitude.
Both variants run at 0.180 to 0.184\,s/frame, over $10\times$ faster than the 1.3B baselines and $13$--$75\times$ faster than the 14B models.
ReCast also maintains competitive T2V generation quality with conditional injection disabled (supplementary \cref{tab:t2v_results}).
Because the backbone stays frozen, ReCast also inherits its long-horizon generation without additional training (supplementary \cref{app:extrapolation}).

\subsection{Subject Switching Results}
\label{sec:condition_switch_results}
\begin{table*}[t]
\centering
\fontsize{8}{10}\selectfont
\setlength{\tabcolsep}{1pt}
\renewcommand{\arraystretch}{1.18}
\definecolor{oursrow}{RGB}{226,237,252}
\definecolor{refgray}{RGB}{120,120,120}
\providecommand{\metrichead}[1]{{\fontsize{7}{8}\selectfont\bfseries #1}}
\providecommand{\switchgroup}[1]{{\fontsize{7}{8}\selectfont\itshape #1}}
\caption{\textbf{Subject switching results on LongLive and Causal Forcing.}
All strategies share an identical prefix and are evaluated over the three chunks following the switch.
Success denotes Switch Success (\%) and Fidelity denotes Subject Fidelity.
LPIPS is computed on non-subject regions against the No switch continuation, and MS is the motion smoothness of a 12-frame clip spanning the switch.
No switch (gray) provides the baseline continuation under the original conditions.
Rescheduling is reproduced on our generator following the procedure of FashionChameleon.
\textbf{Bold} and \underline{underlined} values denote the best and second-best results, excluding No switch.}
\label{tab:switch_fixed}
\begin{tabularx}{\linewidth}{@{}l*{12}{>{\centering\arraybackslash}X}@{}}
\toprule
& \multicolumn{6}{c}{\textbf{LongLive variant}} & \multicolumn{6}{c}{\textbf{Causal Forcing variant}} \\
\cmidrule(lr){2-7}\cmidrule(lr){8-13}
& \switchgroup{Switch} & \multicolumn{2}{c}{\switchgroup{Preservation}} & \multicolumn{3}{c}{\switchgroup{Post-switch quality}} & \switchgroup{Switch} & \multicolumn{2}{c}{\switchgroup{Preservation}} & \multicolumn{3}{c}{\switchgroup{Post-switch quality}} \\
\cmidrule(lr){2-2}\cmidrule(lr){3-4}\cmidrule(lr){5-7}\cmidrule(lr){8-8}\cmidrule(lr){9-10}\cmidrule(lr){11-13}
\textbf{Strategy} & \metrichead{Success\,$\uparrow$} & \metrichead{LPIPS\,$\downarrow$} & \metrichead{MS\,$\uparrow$} & \metrichead{Fidelity\,$\uparrow$} & \metrichead{AES\,$\uparrow$} & \metrichead{GME\,$\uparrow$} & \metrichead{Success\,$\uparrow$} & \metrichead{LPIPS\,$\downarrow$} & \metrichead{MS\,$\uparrow$} & \metrichead{Fidelity\,$\uparrow$} & \metrichead{AES\,$\uparrow$} & \metrichead{GME\,$\uparrow$} \\
\midrule
\textcolor{refgray}{No switch} & \textcolor{refgray}{--} & \textcolor{refgray}{--} & \textcolor{refgray}{0.9928} & \textcolor{refgray}{0.5310} & \textcolor{refgray}{0.3642} & \textcolor{refgray}{0.5453} & \textcolor{refgray}{--} & \textcolor{refgray}{--} & \textcolor{refgray}{0.9162} & \textcolor{refgray}{0.5192} & \textcolor{refgray}{0.3310} & \textcolor{refgray}{0.5235} \\
\midrule
Keep & 1.3 & \textbf{0.0243} & \textbf{0.9923} & 0.5410 & \underline{0.3598} & 0.5531 & 2.0 & \textbf{0.0300} & \textbf{0.9136} & 0.5337 & 0.3246 & 0.5344 \\
Recache~\citep{yang2025longlive} & 0.0 & 0.0715 & \underline{0.9907} & 0.5359 & 0.3528 & 0.5497 & 11.3 & 0.1052 & 0.8817 & 0.5598 & 0.3229 & 0.5572 \\
Clear & \underline{81.2} & 0.7574 & 0.6111 & \underline{0.6432} & 0.2617 & 0.5733 & \textbf{83.4} & 0.7097 & 0.4275 & \textbf{0.6941} & \underline{0.3460} & 0.6012 \\
Rescheduling~\citep{song2026fashionchameleon} & 54.4 & 0.4518 & 0.6898 & 0.6348 & 0.3115 & \underline{0.6393} & 62.9 & 0.3996 & 0.5710 & 0.6674 & \textbf{0.3512} & \underline{0.6348} \\
Random mask & 0.7 & \underline{0.0441} & 0.9871 & 0.5456 & 0.3582 & 0.5573 & 4.6 & \underline{0.0575} & \underline{0.8863} & 0.5495 & 0.3242 & 0.5501 \\
\midrule
\rowcolor{oursrow}\textbf{ReCast} & \textbf{87.2} & 0.1166 & 0.8519 & \textbf{0.6606} & \textbf{0.3664} & \textbf{0.6603} & \textbf{83.4} & 0.1275 & 0.7757 & \underline{0.6778} & 0.3215 & \textbf{0.6430} \\
\bottomrule
\end{tabularx}
\end{table*}

\paragraph{Qualitative results.}
\label{sec:switch_qualitative_results}
In \cref{fig:qual_main}(b), ReCast replaces the woman with the long-haired man in a red beanie and keeps the fence and potted plants.
Keep and Recache retain the woman, Clear introduces block artifacts throughout the frame, and Rescheduling leaves colored specks.
\paragraph{Quantitative results.}
\label{sec:switch_quantitative_results}
\Cref{tab:switch_fixed} shows that ReCast is the only strategy that both switches the subject and preserves the context, with the highest Switch Success (87.2\% on LongLive and 83.4\% on Causal Forcing, tied with Clear) and the highest GME on both backbones.
Clear also switches the subject (81.2\% and 83.4\%) but disrupts the context and the boundary, with LPIPS of 0.7574 and 0.7097, and boundary MS of 0.6111 and 0.4275 against 0.8519 and 0.7757.
Rescheduling, which restarts from the last pre-switch frame, reaches 54.4\% and 62.9\% Switch Success, above Keep and Recache, with LPIPS of 0.4518 and 0.3996 (3.9 and 3.1 times that of ReCast).
Random mask reaches only 0.7\% and 4.6\% Switch Success, indicating that removing as much history as ReCast does is insufficient to switch the subject.
The same grouping of strategies holds under a stricter success rule and with CLIP features (supplementary \cref{app:success_variants}), and a blind user study compares Switch Success with human judgment (supplementary \cref{app:user_study}).
\subsection{Ablation Study}
\label{sec:ablation}
\label{sec:ablation_masking}

\begin{table*}[t]
\centering
\fontsize{8}{10}\selectfont
\setlength{\tabcolsep}{1pt}
\renewcommand{\arraystretch}{1.18}
\definecolor{oursrow}{RGB}{226,237,252}
\providecommand{\metrichead}[1]{{\fontsize{7}{8}\selectfont\bfseries #1}}
\caption{\textbf{Ablations on the Causal Forcing variant.}
(a) Reference-branch training, evaluated with the S2V metrics of \cref{tab:s2v_results}.
(b) Label sources for history masking (defined in supplementary \cref{app:label_sources}); IoU measures agreement with per-chunk segmentation, and all sources except Per-chunk segmentation mask as many tokens as ReCast.
(c) Masked history regions; Masked (\%) is the average share of the visible history tokens that are masked.
Panels (b) and (c) follow the shared-prefix protocol and metrics of \cref{tab:switch_fixed} and reuse its baseline results; Success is Switch Success (\%) and Fidelity is Subject Fidelity.
Latency in (b) is the labeling time in ms per chunk, on top of the 989.5\,ms the generator alone takes. Supplementary \cref{app:additional_ablation} gives additional results and LongLive ablations.}
\label{tab:ablation_results}
\label{tab:ablation_masking}
\textbf{(a) Reference-branch training}\par\vspace{2pt}
\begin{tabularx}{\linewidth}{@{}l>{\hsize=1.0364\hsize\centering\arraybackslash}X>{\hsize=0.7613\hsize\centering\arraybackslash}X>{\hsize=0.7613\hsize\centering\arraybackslash}X>{\hsize=1.5373\hsize\centering\arraybackslash}X>{\hsize=0.8709\hsize\centering\arraybackslash}X>{\hsize=0.9047\hsize\centering\arraybackslash}X>{\hsize=1.1498\hsize\centering\arraybackslash}X>{\hsize=1.1835\hsize\centering\arraybackslash}X>{\hsize=0.7948\hsize\centering\arraybackslash}X@{}}
\toprule
& \multicolumn{1}{c}{\textbf{Aesthetics}} &
\multicolumn{2}{c}{\textbf{Motion}} &
\multicolumn{1}{c}{\textbf{Text Alignment}} &
\multicolumn{5}{c}{\textbf{Subject Fidelity}} \\
\cmidrule(lr){2-2}\cmidrule(lr){3-4}\cmidrule(lr){5-5}\cmidrule(lr){6-10}
\textbf{Method} & \metrichead{AES\,$\uparrow$} & \metrichead{MS\,$\uparrow$} &
\metrichead{MA\,$\uparrow$} & \metrichead{GME\,$\uparrow$} &
\metrichead{CLIP-I\,$\uparrow$} & \metrichead{DINO-I\,$\uparrow$} &
\metrichead{CLIP-I-Seg\,$\uparrow$} & \metrichead{DINO-I-Seg\,$\uparrow$} &
\metrichead{Nexus\,$\uparrow$} \\
\midrule
DMD only & \underline{0.4388} & \underline{0.9642} & \textbf{0.3142} & \textbf{0.7202} & 0.6168 & 0.3885 & 0.6300 & 0.4292 & 0.3823 \\
FCA only & 0.4349 & 0.9229 & 0.0340 & 0.6823 & \underline{0.6248} & \underline{0.4164} & \underline{0.6411} & \underline{0.4400} & \textbf{0.4296} \\
\midrule
\rowcolor{oursrow}\textbf{FCA+DMD (Ours)} & \textbf{0.4667} & \textbf{0.9925} & \underline{0.3135} & \underline{0.6937} & \textbf{0.6586} & \textbf{0.4624} & \textbf{0.6729} & \textbf{0.5086} & \underline{0.4243} \\
\bottomrule
\end{tabularx}
\par\vspace{6pt}
\begin{minipage}[t]{0.525\linewidth}
\centering
\textbf{(b) Label source}\par\vspace{2pt}
\begin{tabularx}{\linewidth}{@{}l>{\hsize=1.0\hsize\centering\arraybackslash}X>{\hsize=1.0\hsize\centering\arraybackslash}X>{\hsize=0.95\hsize\centering\arraybackslash}X>{\hsize=1.03\hsize\centering\arraybackslash}X>{\hsize=1.02\hsize\centering\arraybackslash}X@{}}
\toprule
\textbf{Label source} & \metrichead{IoU\,$\uparrow$} & \metrichead{Success\,$\uparrow$} & \metrichead{LPIPS\,$\downarrow$} & \metrichead{Fidelity\,$\uparrow$} & \metrichead{Latency\,$\downarrow$} \\
\midrule
Random & 0.1283 & 4.6 & \textbf{0.0575} & 0.5495 & -- \\
Per-chunk segmentation & -- & \underline{75.5} & \underline{0.0996} & \underline{0.6697} & 959.6 \\
w/o readout head & \underline{0.3486} & 49.7 & 0.1099 & 0.6535 & \textbf{22.8} \\
\midrule
\rowcolor{oursrow}\textbf{Role Memory (ReCast)} & \textbf{0.5988} & \textbf{83.4} & 0.1275 & \textbf{0.6778} & \underline{23.1} \\
\bottomrule
\end{tabularx}
\end{minipage}\hfill
\begin{minipage}[t]{0.457\linewidth}
\centering
\textbf{(c) Masked tokens}\par\vspace{2pt}
\begin{tabularx}{\linewidth}{@{}l>{\hsize=1.15\hsize\centering\arraybackslash}X>{\hsize=0.95\hsize\centering\arraybackslash}X>{\hsize=0.93\hsize\centering\arraybackslash}X>{\hsize=0.97\hsize\centering\arraybackslash}X@{}}
\toprule
\textbf{Masked tokens} & \metrichead{\mbox{Masked\,(\%)}} & \metrichead{Success\,$\uparrow$} & \metrichead{LPIPS\,$\downarrow$} & \metrichead{Fidelity\,$\uparrow$} \\
\midrule
None (Keep) & 0.0 & 2.0 & \textbf{0.0300} & 0.5337 \\
Background only & 72.3 & 2.6 & 0.5380 & 0.5345 \\
All (Clear) & 100.0 & \textbf{83.4} & 0.7097 & \textbf{0.6941} \\
\midrule
\rowcolor{oursrow}\textbf{Old subject only (ReCast)} & 27.7 & \textbf{83.4} & \underline{0.1275} & \underline{0.6778} \\
\bottomrule
\end{tabularx}
\end{minipage}
\end{table*}
\begin{figure}[t]
\centering
\includegraphics[width=\linewidth]{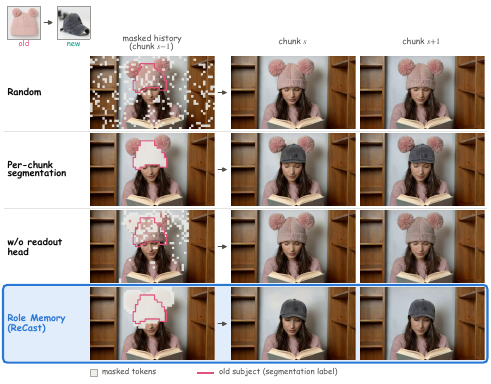}
\caption{\textbf{Label sources for the history mask.}
Rows follow the label sources of \cref{tab:ablation_results}(b).
Left: chunk $s{-}1$ with masked history tokens washed out; right: chunks $s$ and $s{+}1$ after the reference is updated from the pink beanie to the gray cap.
The pink outline marks the old subject given by per-chunk segmentation.
Random and w/o readout head leave most of the beanie unmasked, so it persists; Per-chunk segmentation misses the pom-poms, which remain on the new cap; Role Memory masks the whole beanie, which is then fully replaced by the new gray cap.}
\label{fig:ablation_label}
\end{figure}
We present the ablations on our Causal Forcing variant in \cref{tab:ablation_results} and report the same set of ablations for the LongLive variant in supplementary \cref{app:additional_ablation}.
\paragraph{Reference branch training.}
In \cref{tab:ablation_results}(a), FCA only scores higher than DMD only on all five subject fidelity metrics but leaves the video nearly static (MA 0.0340).
DMD only produces normal motion (MA 0.3142) but has lower subject fidelity.
FCA followed by DMD preserves this motion (MA 0.3135) and achieves the highest scores on AES, MS, and all four CLIP and DINO similarity metrics.
Supplementary \cref{fig:ablation_qual} shows a qualitative comparison of the three variants.
\paragraph{Label source.}
In \cref{tab:ablation_results}(b), Random fails to locate the old subject, with an IoU of only 0.13 against the segmentation labels. Without the readout head, uniformly averaging the reference-attention features over all 60 heads yields an IoU of only 0.35 and a Switch Success of 49.7\%, 33.7 points below Role Memory at nearly the same cost (22.8 vs.\ 23.1\,ms per chunk).
Role Memory achieves the highest IoU (0.60), Switch Success (83.4\%), and Subject Fidelity (0.6778).
\Cref{fig:ablation_label} shows an example where the per-chunk segmentation label misses part of the old subject and that part persists after the switch, whereas Role Memory masks it.
When the two mask a similar share of the history, Role Memory performs on par with Per-chunk segmentation (supplementary \cref{tab:mask_variants}).
It also runs no external model and adds only 23.1\,ms per chunk, whereas Per-chunk segmentation adds 959.6\,ms, 41.5 times as much.
\paragraph{Masked tokens.}
In \cref{tab:ablation_results}(c), Background only masks the complement of the ReCast labels and leaves the old subject in the history.
It removes 72.3\% of the history yet reaches just 2.6\% Switch Success, with an LPIPS of 0.5380 against 0.7097 for Clear.
Masking only the old subject removes 27.7\% of the history and matches Clear in Switch Success (83.4\%) at 18\% of its LPIPS.
The old-subject tokens therefore block the switch, whereas the remaining history preserves the context.
We also ablate the threshold $\tau$ and the dilation of \cref{eq:mhr_set}; a lower threshold and the dilation each raise Switch Success at the cost of context preservation (supplementary \cref{tab:mask_variants}(b)).

\section{Conclusion}
We presented \textbf{ReCast}, which adds reference conditioning and on-the-fly subject switching to causal streaming video generators while keeping the backbone frozen.
FCA and reference-conditioned DMD calibrate a pretrained reference branch to the few-step backbone in 100 steps each, yielding leading subject fidelity among S2V models of the same scale at over $10\times$ lower latency.
For switching, we showed that the outcome depends not on how much of the cached history is removed but on which part.
Role Memory locates each subject in the history from the generator's own reference attention with a 2.46M-parameter head, and Memory-Guided History Routing withholds only the previous subject's tokens after a reference update.
On SwitchBench, our shared-prefix benchmark for subject replacement, scene preservation, and temporal continuity, ReCast switches the subject in 87.2\% and 83.4\% of the cases on LongLive and Causal Forcing, with less than one fifth of the context distortion of clearing the cache.
These results suggest that the history of a causal generator need not be kept or discarded as a whole: it can be accessed selectively, according to what each token depicts.

{
    \small
    \bibliographystyle{ieeenat_fullname}
    \bibliography{main}
}
\clearpage
\maketitlesupplementary
\setcounter{section}{0}
\setcounter{table}{0}
\setcounter{figure}{0}
\setcounter{equation}{0}
\renewcommand{\thesection}{\Alph{section}}
\renewcommand{\thetable}{S\arabic{table}}
\renewcommand{\thefigure}{S\arabic{figure}}
\renewcommand{\theequation}{S\arabic{equation}}
\renewcommand{\theHsection}{supp.\Alph{section}}
\renewcommand{\theHtable}{supp.\arabic{table}}
\renewcommand{\theHfigure}{supp.\arabic{figure}}
\renewcommand{\theHequation}{supp.\arabic{equation}}

\Cref{app:experimental_details} gives the training, benchmark, metric, and switching-baseline details, together with the T2V results.
\Cref{app:additional_ablation} reports further ablations, including those on the LongLive variant.
\Cref{app:additional_s2v} gives the settings of the S2V baselines, and \cref{app:additional_switching} gives additional subject switching results.
\Cref{app:extrapolation} shows long videos and multi-round switching, and \cref{app:user_study} reports the user study.

\section{Additional Experimental Details}
\label{app:experimental_details}

\paragraph{Training details.}
We initialize the reference branch from VACE~\citep{jiang2025vace} and train it on a frozen causal backbone in two stages: Few-Step Conditioning Alignment (FCA), a paired velocity regression at the generator's four noise levels, followed by reference-conditioned DMD on autoregressive rollouts of the generator.
Within the generator, only the reference branch is updated in both stages. DMD additionally trains an auxiliary fake score model online on the generated rollouts.
We then freeze both the causal backbone and the reference branch and train the Role Memory readout head on rollouts of the frozen generator, with token labels obtained by segmenting the subjects in decoded rollouts with Grounding DINO~\citep{liu2024grounding} and SAM2~\citep{ravi2024sam2} and assigning each segment to its reference by DINO feature similarity.
For FCA, we sample from approximately 4K multi-subject sets of references and prompts in the high-quality subset of the OpenS2V training data~\citep{yuan2026opens2v}, with the corresponding training videos synthesized by VACE-14B.
Each target chunk draws its noise level uniformly from the four levels $\sigma\in\{1,\,0.9375,\,0.8333,\,0.625\}$, obtained by shifting the timesteps $1000$, $750$, $500$, and $250$.
The reference loss weight is $\lambda_{\mathrm{ref}}=0.25$.
We use Adam ($\beta_1=0$) with a learning rate of $2\times10^{-6}$, zero weight decay, a gradient clipping threshold of $10$, and a total batch size of $32$.
For DMD, we generate rollouts from sets sampled from approximately 8K sets of references and prompts that come from the same subset but are not used by FCA, initialize the fake score model from the pretrained VACE model, i.e., the bidirectional Wan 1.3B model~\citep{wan2025wan} with its reference branch, so that it is conditioned on both the text and the references as in \cref{eq:dmd}, and set the learning rates of the reference branch and the fake score model to $1\times10^{-5}$ and $2\times10^{-6}$, respectively, with a weight decay of $0.01$ and a total batch size of $32$.
FCA and DMD are trained for $100$ steps each on $8$ H800 GPUs.
The readout head is trained separately for each backbone with the same architecture and schedule: $9{,}000$ steps on one H800 GPU at a learning rate of $1\times10^{-4}$, with $200$ warm-up steps, cosine decay, and a batch of $8$ rollouts, which takes about $6$ GPU-hours per backbone.
The training set contains approximately 1.9K rollouts per backbone, each with at most $10$ chunks ($7.3$\,s) and at most one reference update.
Since the readout head does not exist yet when these rollouts are generated, the old subject's history tokens at such an update are masked using its token labels.
The reference images and prompts of this training set do not overlap with those of SwitchBench.
The selected blocks $\mathcal S$ are blocks $8$, $12$, $16$, $20$, and $24$ of the $30$-block backbone, each with $H=12$ attention heads.
In \cref{eq:mhr_set}, MHR uses the threshold $\tau=0.3$.
Unless stated otherwise, all experiments use the same fixed random seed.

\paragraph{S2V benchmark.}
We evaluate S2V generation on OpenS2V-Eval~\citep{yuan2026opens2v}, which contains $180$ test cases: $90$ single-subject and $90$ multi-subject cases.
The set covers people, animals, objects, and their combinations across diverse backgrounds and actions, with both real and synthetic reference images.

\paragraph{T2V benchmark and protocol.}
\label{app:vbench_protocol}
For T2V generation, we compare against CausVid~\citep{yin2025causvid}, Self Forcing~\citep{huang2025selfforcing}, and the backbones of our two variants, LongLive~\citep{yang2025longlive} and Causal Forcing~\citep{zhu2026causal}, and report the total, quality, and semantic scores of VBench~\citep{huang2024vbench} together with four of its dimensions.
All four models are evaluated under the standard T2V protocol of VBench with all 16 dimensions.
They generate $81$ frames at $832\times480$ and $16$\,fps from the text prompt alone, without prompt rewriting.
ReCast keeps the backbone frozen, and with the reference branch disabled, each variant reduces to its backbone. The rows marked $\dagger$ in \cref{tab:t2v_results} therefore report the backbone scores.

\begin{table*}[!htbp]
\centering
\fontsize{8}{10}\selectfont
\setlength{\tabcolsep}{1pt}
\renewcommand{\arraystretch}{1.18}
\definecolor{oursrow}{RGB}{226,237,252}
\providecommand{\metrichead}[1]{{\fontsize{7}{8}\selectfont\bfseries #1}}
\caption{\textbf{T2V generation results on VBench.}
With the reference branch disabled, each ReCast variant reduces to its frozen backbone, so the rows marked $\dagger$ report the backbone scores.
\textbf{Bold} and \underline{underlined} values denote the \textbf{best} and \underline{second}-best results.}
\label{tab:t2v_results}
\begingroup
\begin{tabularx}{\linewidth}{@{}l>{\hsize=0.7310\hsize\centering\arraybackslash}X>{\hsize=0.7678\hsize\centering\arraybackslash}X>{\hsize=0.8694\hsize\centering\arraybackslash}X>{\hsize=0.7676\hsize\centering\arraybackslash}X>{\hsize=1.0551\hsize\centering\arraybackslash}X>{\hsize=1.5000\hsize\centering\arraybackslash}X>{\hsize=1.3091\hsize\centering\arraybackslash}X@{}}
\toprule
& \multicolumn{3}{c}{\textbf{Overall Scores}} &
\multicolumn{4}{c}{\textbf{Temporal Consistency and Dynamics}} \\
\cmidrule(lr){2-4}\cmidrule(lr){5-8}
\textbf{Method} & \metrichead{Total\,$\uparrow$} &
\metrichead{Quality\,$\uparrow$} & \metrichead{Semantic\,$\uparrow$} &
\metrichead{Subject\,$\uparrow$} & \metrichead{Background\,$\uparrow$} &
\metrichead{Motion Smoothness\,$\uparrow$} & \metrichead{Dynamic Degree\,$\uparrow$} \\
\midrule
CausVid & 80.74 & 83.66 & 69.07 & 0.9644 & 0.9569 & 0.9807 & 0.6250 \\
Self Forcing & \underline{82.03} & \underline{84.74} & \textbf{71.20} & 0.9624 & \underline{0.9588} & \textbf{0.9865} & \underline{0.6750} \\
\midrule
\rowcolor{oursrow}LongLive / \textbf{Ours}$^{\dagger}$ & 81.39 & 84.06 & 70.69 & \textbf{0.9686} & \textbf{0.9615} & \underline{0.9828} & 0.6056 \\
\rowcolor{oursrow}Causal Forcing / \textbf{Ours}$^{\dagger}$ & \textbf{82.62} & \textbf{85.52} & \underline{71.01} & \underline{0.9672} & 0.9555 & 0.9820 & \textbf{0.7722} \\
\bottomrule
\end{tabularx}
\endgroup
\end{table*}

\begin{figure*}[!htbp]
\centering
\includegraphics[width=\linewidth]{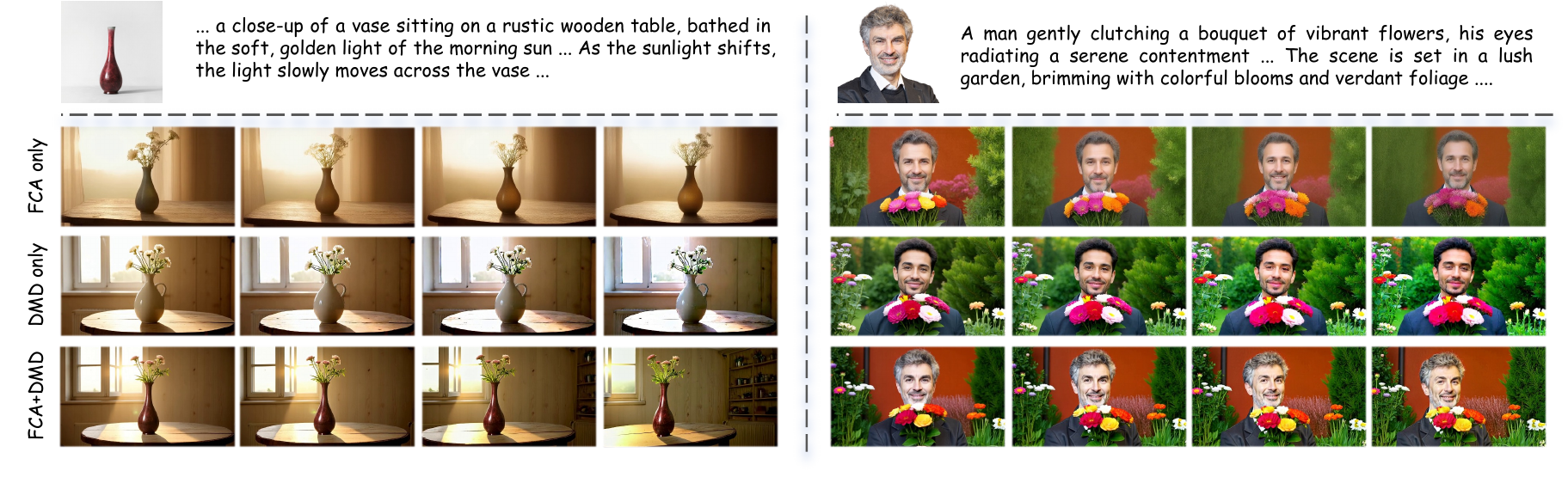}
\caption{\textbf{Qualitative comparison of the ablation variants on our Causal Forcing variant.}
The left example depicts a vase on a wooden table; the right depicts a man holding a bouquet in a garden.
Reference images and prompt excerpts are shown above each example.
Rows show FCA only, DMD only, and FCA+DMD (Ours) from top to bottom, with frames ordered chronologically from left to right.}
\label{fig:ablation_qual}
\end{figure*}

\begin{table*}[!htbp]
\centering
\fontsize{8}{10}\selectfont
\setlength{\tabcolsep}{1pt}
\renewcommand{\arraystretch}{1.18}
\definecolor{oursrow}{RGB}{226,237,252}
\providecommand{\metrichead}[1]{{\fontsize{7}{8}\selectfont\bfseries #1}}
\caption{\textbf{Ablation of the reference-branch training stages on the LongLive variant.}
Same protocol and metrics as \cref{tab:ablation_results}(a).}
\label{tab:ablation_results_longlive}
\begin{tabularx}{\linewidth}{@{}l>{\hsize=1.0364\hsize\centering\arraybackslash}X>{\hsize=0.7613\hsize\centering\arraybackslash}X>{\hsize=0.7613\hsize\centering\arraybackslash}X>{\hsize=1.5373\hsize\centering\arraybackslash}X>{\hsize=0.8709\hsize\centering\arraybackslash}X>{\hsize=0.9047\hsize\centering\arraybackslash}X>{\hsize=1.1498\hsize\centering\arraybackslash}X>{\hsize=1.1835\hsize\centering\arraybackslash}X>{\hsize=0.7948\hsize\centering\arraybackslash}X@{}}
\toprule
& \multicolumn{1}{c}{\textbf{Aesthetics}} &
\multicolumn{2}{c}{\textbf{Motion}} &
\multicolumn{1}{c}{\textbf{Text Alignment}} &
\multicolumn{5}{c}{\textbf{Subject Fidelity}} \\
\cmidrule(lr){2-2}\cmidrule(lr){3-4}\cmidrule(lr){5-5}\cmidrule(lr){6-10}
\textbf{Method} & \metrichead{AES\,$\uparrow$} & \metrichead{MS\,$\uparrow$} &
\metrichead{MA\,$\uparrow$} & \metrichead{GME\,$\uparrow$} &
\metrichead{CLIP-I\,$\uparrow$} & \metrichead{DINO-I\,$\uparrow$} &
\metrichead{CLIP-I-Seg\,$\uparrow$} & \metrichead{DINO-I-Seg\,$\uparrow$} &
\metrichead{Nexus\,$\uparrow$} \\
\midrule
DMD only & \textbf{0.4607} & \textbf{0.9957} & \underline{0.2409} & \underline{0.7252} & 0.6077 & \underline{0.3714} & 0.6199 & \underline{0.4059} & 0.3257 \\
FCA only & 0.4277 & 0.9247 & 0.0610 & 0.7071 & \underline{0.6079} & \textbf{0.3906} & \textbf{0.6336} & \textbf{0.4076} & \underline{0.3918} \\
\midrule
\rowcolor{oursrow}\textbf{FCA+DMD (Ours)} & \underline{0.4575} & \underline{0.9892} & \textbf{0.4006} & \textbf{0.7277} & \textbf{0.6086} & 0.3546 & \underline{0.6266} & 0.4038 & \textbf{0.4052} \\
\bottomrule
\end{tabularx}
\end{table*}

\paragraph{SwitchBench.}
SwitchBench contains $27$ base references from five categories: person, hat, necklace, glasses, and earrings.
Each base reference is paired with two other references of the same category, giving $54$ reference pairs, and each pair is switched at chunk $s\in\{4,7,10\}$ (zero-based), for a total of $162$ cases.
Each prompt specifies a background, a person, and an action. For person switching, it describes the person in the reference image, and for accessory switching, it describes the person wearing the reference accessory.
Each case has one reference image before the switch and one after it.
At the beginning of chunk $s$, the prompt is updated from $y$ to $y'$, and the latent of $I_j$ in $r$ is replaced by that of $I_j'$.
All videos are generated at $832\times480$.
Both generators attend to $12$ latent frames: the chunk being generated, the $6$ most recent latent frames before it, and the $3$ earliest latent frames, which are always retained.
Masked (\%) and IoU are computed over these $9$ history frames.

\paragraph{Evaluation metrics and switching protocols.}
Aesthetics (AES), Motion Smoothness (MS), Motion Amplitude (MA), and GME measure visual quality, temporal smoothness, motion magnitude, and text-video alignment, respectively.
We compute Aesthetics, Motion Smoothness, Motion Amplitude, GME, and Nexus following the official OpenS2V implementation~\citep{yuan2026opens2v}.
Aesthetics averages frame scores predicted by an MLP from normalized CLIP image embeddings.
Motion Smoothness scores sliding video windows with Q-Align and returns one minus the fraction of frames flagged by thresholded changes between adjacent window scores.
Motion Amplitude takes the absolute value of the mean of spatially downsampled Farneb\"ack optical-flow components over consecutive frame pairs.
GME averages cosine similarities between the text prompt and sampled frames in the GME embedding space.

We evaluate subject consistency in both single- and multi-subject generation using CLIP-I, DINO-I, CLIP-I-Seg, DINO-I-Seg, and Nexus.
For reference consistency, given a reference image $I_r$ and generated video frames $\{I_t\}_{t=1}^{T}$, CLIP-I and DINO-I measure the average frame-to-reference cosine similarity in the corresponding feature spaces:
\[
S_f =
\frac{1}{T}
\sum_{t=1}^{T}
\frac{
f(I_t)^\top f(I_r)
}{
\|f(I_t)\|_2 \|f(I_r)\|_2
},
\]
where $f$ denotes either the CLIP or DINO image encoder.
On OpenS2V-Eval, CLIP-I-Seg and DINO-I-Seg follow the same computation but restrict the comparison to the target subject regions detected with YOLO-World~\citep{cheng2024yoloworld} and segmented with SAM2~\citep{ravi2024sam2}, thereby reducing the influence of background content on subject-consistency evaluation.

Nexus uses image-prompted YOLO-World to localize the reference subjects and filters detections by confidence and crop--category similarity in the GME embedding space.
It averages the GME cosine similarities between the accepted crops and their reference images and then divides by the number of frames with YOLO-World detections before this filtering.
AES, MS, MA, GME, and Nexus use the official score normalization.

For the shared-prefix comparison in \cref{tab:switch_fixed}, the chunks before the switching chunk $s$ are generated once per case and backbone under the original conditions $(y,I_j)$, and every strategy continues from this shared history.
Switch Success, Subject Fidelity, AES, GME, and the context LPIPS are computed on chunks $s$, $s+1$, and $s+2$, and the boundary MS on the last six frames before the update and the first six frames after it.
Subject Fidelity and GME are measured against the updated conditions $(y',I_j')$.
Each score is computed per case, and the continuous scores are then averaged over the $162$ cases, which cover $s\in\{4,7,10\}$, except as noted below for Subject Fidelity and LPIPS. Switch Success uses the retained cases defined below.
Let $d_{\mathrm{new}}$ and $d_{\mathrm{old}}$ denote the DINO-I-Seg similarities of the subject region to the new and the original reference, respectively, averaged over the frames of each chunk in which the subject is detected and then over the post-switch chunks in which it is detected.
On SwitchBench, the subject region of each frame is detected by querying Grounding DINO~\citep{liu2024grounding} with a phrase naming the subject and is segmented with SAM2~\citep{ravi2024sam2}. Similarities are computed with DINO ViT-S/16 features.
\textbf{Switch Success} is the percentage of cases with $d_{\mathrm{new}}>d_{\mathrm{old}}$, i.e., cases whose post-switch subject is closer to the new reference than to the original one. A case in which the subject is never detected counts as a failure.
Switch Success is meant to measure the effect of the switch, so a case is informative only if the criterion is not already met without one.
In $13$ of the $162$ cases on the LongLive variant and $11$ on the Causal Forcing variant, the No-switch continuation already satisfies $d_{\mathrm{new}}>d_{\mathrm{old}}$.
Counting these cases would credit a strategy with a switch that it did not produce, so we leave them out for every strategy, which also gives all strategies of a backbone the same denominator.
Switch Success, its Strict and CLIP variants, and the per-chunk success rates are therefore reported over the $149$ and $151$ \emph{retained} cases.
ReCast switches the subject in $130$ and $126$ of them ($87.2\%$ and $83.4\%$ in \cref{tab:switch_fixed}). In the others, the subject after the switch is either not closer to the new reference than to the original one or never detected.
This choice does not affect the continuous scores, and \cref{app:success_variants} also reports Switch Success on all $162$ cases, where the grouping of the strategies is the same.
\textbf{Subject Fidelity} is the mean of $d_{\mathrm{new}}$ over the cases with a detected subject.
\textbf{Context preservation} measures how well the context, i.e., everything outside the subject region, is kept, and is reported as LPIPS~\citep{zhang2018unreasonable}. Each post-switch frame is compared with the frame at the same position in the No-switch continuation of the same case. The subject masks of the two frames, obtained in the same way, are merged and dilated by 8 pixels, and LPIPS with the AlexNet backbone is computed only on the remaining pixels by averaging its spatial distance map over them. Frames in which fewer than 5\% of the pixels remain are skipped, which removes two Clear cases on the Causal Forcing variant and the first post-switch chunk of seven Clear cases on the LongLive variant. The score is averaged over the remaining frames of each chunk and then over the chunks that keep at least one frame. The No-switch row itself has no value.
\textbf{Boundary smoothness}, the MS column of \cref{tab:switch_fixed}, is the Motion Smoothness of the 12-frame clip formed by the last six frames of chunk $s-1$ and the first six frames of chunk $s$, computed on full frames without any masking.
AES and GME are averaged over the three chunks, and AES uses the same normalization as in \cref{tab:s2v_results}.

\begin{table*}[!htbp]
\centering
\fontsize{8}{10}\selectfont
\setlength{\tabcolsep}{1pt}
\renewcommand{\arraystretch}{1.18}
\definecolor{oursrow}{RGB}{226,237,252}
\providecommand{\metrichead}[1]{{\fontsize{7}{8}\selectfont\bfseries #1}}
\caption{\textbf{Full results of the history-masking ablation on both backbones.}
All metrics of the ablation whose Causal Forcing rows are reported in \cref{tab:ablation_masking}(b, c), with the same protocol, latency definition, and marks.
Latency is the time, in ms, that each label source adds per chunk. The generator alone takes 989.5\,ms per chunk on Causal Forcing and 1074.8\,ms on LongLive, and Random requires no additional forward pass and was not timed.}
\label{tab:ablation_masking_full}
\textbf{(a) Label source}\par\vspace{2pt}
\begin{tabularx}{\linewidth}{@{}l*{8}{>{\centering\arraybackslash}X}@{}}
\toprule
\textbf{Label source} & \metrichead{IoU\,$\uparrow$} & \metrichead{Success\,$\uparrow$} & \metrichead{LPIPS\,$\downarrow$} & \metrichead{MS\,$\uparrow$} & \metrichead{Fidelity\,$\uparrow$} & \metrichead{AES\,$\uparrow$} & \metrichead{GME\,$\uparrow$} & \metrichead{Latency\,$\downarrow$} \\
\midrule
\multicolumn{9}{@{}l}{\textit{Causal Forcing variant}} \\
Random & 0.1283 & 4.6 & \textbf{0.0575} & \textbf{0.8863} & 0.5495 & \underline{0.3242} & 0.5501 & -- \\
Per-chunk segmentation & -- & \underline{75.5} & \underline{0.0996} & 0.8210 & \underline{0.6697} & \textbf{0.3288} & \underline{0.6359} & 959.6 \\
w/o readout head & \underline{0.3486} & 49.7 & 0.1099 & \underline{0.8544} & 0.6535 & 0.3201 & 0.6229 & \textbf{22.8} \\
\rowcolor{oursrow}\textbf{Role Memory (ReCast)} & \textbf{0.5988} & \textbf{83.4} & 0.1275 & 0.7757 & \textbf{0.6778} & 0.3215 & \textbf{0.6430} & \underline{23.1} \\
\midrule
\multicolumn{9}{@{}l}{\textit{LongLive variant}} \\
Random & 0.1267 & 0.7 & \textbf{0.0441} & \textbf{0.9871} & 0.5456 & 0.3582 & 0.5573 & -- \\
Per-chunk segmentation & -- & \underline{72.5} & \underline{0.0873} & 0.8755 & 0.6527 & \textbf{0.3757} & 0.6528 & 955.8 \\
w/o readout head & \underline{0.4069} & 55.7 & 0.0957 & \underline{0.9012} & \underline{0.6602} & \underline{0.3668} & \underline{0.6535} & \underline{23.7} \\
\rowcolor{oursrow}\textbf{Role Memory (ReCast)} & \textbf{0.6021} & \textbf{87.2} & 0.1166 & 0.8519 & \textbf{0.6606} & 0.3664 & \textbf{0.6603} & \textbf{23.1} \\
\bottomrule
\end{tabularx}
\par\vspace{5pt}
\textbf{(b) Masked tokens}\par\vspace{2pt}
\begin{tabularx}{\linewidth}{@{}l*{7}{>{\centering\arraybackslash}X}@{}}
\toprule
\textbf{Masked tokens} & \metrichead{Masked (\%)} & \metrichead{Success\,$\uparrow$} & \metrichead{LPIPS\,$\downarrow$} & \metrichead{MS\,$\uparrow$} & \metrichead{Fidelity\,$\uparrow$} & \metrichead{AES\,$\uparrow$} & \metrichead{GME\,$\uparrow$} \\
\midrule
\multicolumn{8}{@{}l}{\textit{Causal Forcing variant}} \\
None (Keep) & 0.0 & 2.0 & \textbf{0.0300} & \textbf{0.9136} & 0.5337 & \underline{0.3246} & 0.5344 \\
Background only & 72.3 & 2.6 & 0.5380 & 0.6764 & 0.5345 & 0.2946 & 0.5104 \\
All (Clear) & 100.0 & \textbf{83.4} & 0.7097 & 0.4275 & \textbf{0.6941} & \textbf{0.3460} & \underline{0.6012} \\
\rowcolor{oursrow}\textbf{Old subject only (ReCast)} & 27.7 & \textbf{83.4} & \underline{0.1275} & \underline{0.7757} & \underline{0.6778} & 0.3215 & \textbf{0.6430} \\
\midrule
\multicolumn{8}{@{}l}{\textit{LongLive variant}} \\
None (Keep) & 0.0 & 1.3 & \textbf{0.0243} & \textbf{0.9923} & 0.5410 & \underline{0.3598} & 0.5531 \\
Background only & 72.9 & 0.7 & 0.5973 & 0.6461 & 0.5402 & 0.2805 & 0.5106 \\
All (Clear) & 100.0 & \underline{81.2} & 0.7574 & 0.6111 & \underline{0.6432} & 0.2617 & \underline{0.5733} \\
\rowcolor{oursrow}\textbf{Old subject only (ReCast)} & 27.1 & \textbf{87.2} & \underline{0.1166} & \underline{0.8519} & \textbf{0.6606} & \textbf{0.3664} & \textbf{0.6603} \\
\bottomrule
\end{tabularx}
\end{table*}

\paragraph{Latency of the label sources.}
\Cref{tab:ablation_results}(b) and \cref{tab:ablation_masking_full} time one chunk rather than a whole video: its generation and the forward pass that writes it to the cache take $989.5$\,ms on Causal Forcing and $1074.8$\,ms on LongLive, to which each label source adds the listed time.
The generator and Role Memory timings are averaged over $20$ cases of $11$ chunks each on one otherwise idle H800 GPU, excluding model loading and warm-up.
This per-chunk time is reported separately from the end-to-end time per saved frame in \cref{tab:s2v_results}, which is defined in \cref{app:additional_s2v}.

\paragraph{Switching baselines.}
The switching comparison in \cref{tab:switch_fixed} is run on both our LongLive and Causal Forcing variants. The qualitative comparison with the baselines in \cref{fig:qual_main}(b) uses the Causal Forcing variant, and the long-video and multi-round examples in \cref{fig:teaser} use the LongLive variant.
We compare four switching baselines, all using our generator with Role Memory disabled.
At the switching chunk, all strategies except No switch receive the updated text prompt and reference image.
\textbf{Keep} retains the existing KV cache without recomputation.
\textbf{Recache} follows the KV recaching strategy that LongLive~\citep{yang2025longlive} uses for prompt switching: it recomputes the KV cache of the visible history under the updated prompt and reference image.
\textbf{Clear} discards the entire pre-switch KV cache before generating the switching chunk.
\textbf{Rescheduling} adapts the KV cache rescheduling of FashionChameleon~\citep{song2026fashionchameleon} to our generator: it discards the pre-switch KV cache, decodes the last pre-switch frame, and adds it as an extra reference image, whereas FashionChameleon uses it to replace the previous reference.
We further include two controls.
\textbf{Random mask} applies MHR to as many history tokens as ReCast masks in the same case, selected at random rather than by the Role Memory location maps, and, like ReCast, keeps them masked in the following chunks.
\textbf{No switch} continues under the original prompt and reference image. It is the reference continuation for the LPIPS scores and gives the Subject Fidelity level obtained without a switch.
Every strategy except No switch thus generates the switching chunk from the same shared prefix and under the same updated prompt and reference image as ReCast. The strategies differ only in how they handle the pre-switch cache, and Rescheduling also adds the last pre-switch frame as a reference.
\Cref{app:additional_switching} tests whether the updated conditions alone switch the subject.

\begin{figure*}[!htbp]
\centering
\includegraphics[width=\linewidth]{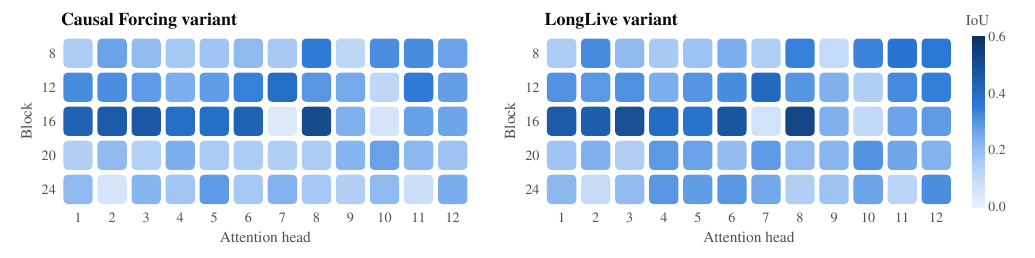}
\caption{\textbf{Localization by individual attention heads.}
Each tile is one head, colored by the IoU between its top-ranked history tokens and the per-chunk segmentation labels, keeping as many tokens as ReCast masks in the same case, averaged over the $162$ SwitchBench cases.
Rows are the five blocks read by Role Memory, and columns are their $12$ heads.}
\label{fig:perhead}
\end{figure*}

\paragraph{Label sources in the masking ablation.}
\label{app:label_sources}
\Cref{tab:ablation_results}(b) compares alternative label sources for MHR.
The w/o readout head variant scores history tokens directly from the reference-attention features of \cref{eq:refattn_feat} with a fixed rule: the logsumexp feature of each block and head is standardized over the candidate tokens and averaged over all 60 block--head pairs.
It masks the tokens it ranks highest, as many as ReCast masks in the same case, and Random masks the same number of tokens at random positions. Per-chunk segmentation instead decodes every history chunk, segments the old subject with Grounding DINO and SAM2, and masks all marked tokens.
IoU is computed at the token level between the final masked set of each label source and the tokens marked by per-chunk segmentation in the history visible at the switch.

\section{Additional Ablation Results}
\label{app:additional_ablation}
\label{app:qualitative_ablation}
The ablations in the main paper (\cref{tab:ablation_results}) are reported on the Causal Forcing variant.
This section adds a qualitative comparison of the training stages, the same ablations on the LongLive variant, all metrics of the history-masking ablation on both backbones, the ablation of the threshold and dilation, and the localization ability of individual attention heads.

\paragraph{Qualitative results.}
\Cref{fig:ablation_qual} illustrates the preservation of distinctive reference attributes across the training variants of our Causal Forcing variant.
For the vase, ReCast retains the dark red color and elongated neck, whereas FCA only renders a brown vase with a shorter neck and DMD only produces a pale vase with a handle.
For the portrait, ReCast and FCA only reproduce the reference's graying hair, while DMD only produces dark hair.

\paragraph{Reference-branch training on the LongLive variant.}
\Cref{tab:ablation_results_longlive} repeats the ablation of \cref{tab:ablation_results}(a) on the LongLive variant.
As on Causal Forcing, FCA only attains higher subject fidelity than DMD only on all five metrics (e.g., DINO-I 0.3906 vs.\ 0.3714) but produces little motion (amplitude 0.0610), and DMD only shows the reverse (0.2409).
Their combination reaches the highest motion amplitude (0.4006), GME, and Nexus of the three, and exceeds FCA only in aesthetics and motion smoothness.

\paragraph{History masking on both backbones.}
\Cref{tab:ablation_masking_full} lists all metrics of the history-masking ablation on both backbones. The main paper reports the Causal Forcing rows in \cref{tab:ablation_masking}(b, c).
On the LongLive variant, w/o readout head and Random each mask 27.1\% of the visible history on average, as ReCast does, and Per-chunk segmentation masks 19.1\%.
Random reaches a Switch Success of 0.7\% and w/o readout head 55.7\%, whereas Per-chunk segmentation and Role Memory reach 72.5\% and 87.2\%, respectively.
Role Memory gives the highest Switch Success, together with the highest Subject Fidelity and GME.
Its IoU with the segmentation labels is 0.60, against 0.41 without the readout head and 0.13 for Random.
Role Memory adds 23.1\,ms (2.1\%) to the 1074.8\,ms that the generator alone takes per chunk, whereas Per-chunk segmentation adds 955.8\,ms, 41.4 times the cost of Role Memory.
For the masked tokens, masking only the background removes 72.9\% of the history, yet its Switch Success is 0.7\%, with an LPIPS of 0.5973 against 0.7574 for Clear.
Masking only the old subject removes 27.1\% of the history; its Switch Success exceeds Clear's (87.2\% vs.\ 81.2\%), at 15\% of Clear's LPIPS (0.1166 vs.\ 0.7574).

\paragraph{Dilation and threshold.}
\Cref{tab:mask_variants}(a) applies the one-token dilation of MHR (\cref{eq:mhr_set}) to the Per-chunk segmentation labels, and \cref{tab:mask_variants}(b) varies the threshold $\tau$ and the dilation of \cref{eq:mhr_set}.
On both backbones, a lower threshold and the dilation each enlarge the masked set and raise Switch Success, while LPIPS increases. ReCast uses $\tau=0.3$ with the dilation.
At a similar masked share of the history, Role Memory performs on par with Per-chunk segmentation on the Causal Forcing variant (76.8\% vs.\ 75.5\% at about 20\%, and 81.5\% vs.\ 80.8\% at about 25\%) and better on the LongLive variant (77.2\% vs.\ 72.5\%, and 82.6\% vs.\ 74.5\%).
With the dilation applied to both, Role Memory reaches $83.4\%$ and $87.2\%$ against $80.8\%$ and $74.5\%$ for Per-chunk segmentation.

\begin{table*}[!htbp]
\centering
\fontsize{8}{10}\selectfont
\setlength{\tabcolsep}{1pt}
\renewcommand{\arraystretch}{1.18}
\definecolor{oursrow}{RGB}{226,237,252}
\providecommand{\metrichead}[1]{{\fontsize{7}{8}\selectfont\bfseries #1}}
\caption{\textbf{Dilation and threshold of the masked set.}
(a) Per-chunk segmentation with and without the one-token dilation used by MHR.
(b) MHR on the Role Memory maps with threshold $\tau$, with or without the dilation of \cref{eq:mhr_set}. The shaded row is the setting used by ReCast.
Same protocol and metrics as \cref{tab:ablation_masking_full}. Masked is the average share of the visible history.}
\label{tab:mask_variants}
\textbf{(a) Per-chunk segmentation with dilation}\par\vspace{2pt}
\begin{tabularx}{\linewidth}{@{}l*{5}{>{\centering\arraybackslash}X}@{}}
\toprule
\textbf{Label source} & \metrichead{Masked (\%)} & \metrichead{Success\,$\uparrow$} & \metrichead{LPIPS\,$\downarrow$} & \metrichead{MS\,$\uparrow$} & \metrichead{Fidelity\,$\uparrow$} \\
\midrule
\multicolumn{6}{@{}l}{\textit{Causal Forcing variant}} \\
Per-chunk segmentation & 19.4 & 75.5 & \textbf{0.0996} & \textbf{0.8210} & 0.6697 \\
Per-chunk segmentation, dilated & 25.7 & \underline{80.8} & \underline{0.1136} & \underline{0.7896} & \textbf{0.6779} \\
\rowcolor{oursrow}\textbf{Role Memory (ReCast)} & 27.7 & \textbf{83.4} & 0.1275 & 0.7757 & \underline{0.6778} \\
\midrule
\multicolumn{6}{@{}l}{\textit{LongLive variant}} \\
Per-chunk segmentation & 19.1 & 72.5 & \textbf{0.0873} & \textbf{0.8755} & 0.6527 \\
Per-chunk segmentation, dilated & 25.3 & \underline{74.5} & \underline{0.1006} & \underline{0.8632} & \underline{0.6543} \\
\rowcolor{oursrow}\textbf{Role Memory (ReCast)} & 27.1 & \textbf{87.2} & 0.1166 & 0.8519 & \textbf{0.6606} \\
\bottomrule
\end{tabularx}
\par\vspace{5pt}
\textbf{(b) Threshold and dilation of MHR}\par\vspace{2pt}
\begin{tabularx}{\linewidth}{@{}cc*{5}{>{\centering\arraybackslash}X}@{}}
\toprule
\metrichead{$\tau$} & \metrichead{Dilation} & \metrichead{Masked (\%)} & \metrichead{Success\,$\uparrow$} & \metrichead{LPIPS\,$\downarrow$} & \metrichead{MS\,$\uparrow$} & \metrichead{Fidelity\,$\uparrow$} \\
\midrule
\multicolumn{7}{@{}l}{\textit{Causal Forcing variant}} \\
$0.5$ & no & 18.1 & 74.2 & \textbf{0.0927} & \textbf{0.8282} & \underline{0.6831} \\
$0.5$ & yes & 25.1 & \underline{81.5} & 0.1178 & 0.7989 & 0.6662 \\
$0.3$ & no & 20.2 & 76.8 & \underline{0.1023} & \underline{0.8241} & \textbf{0.6858} \\
\rowcolor{oursrow}$\mathbf{0.3}$ & \textbf{yes} & 27.7 & \textbf{83.4} & 0.1275 & 0.7757 & 0.6778 \\
\midrule
\multicolumn{7}{@{}l}{\textit{LongLive variant}} \\
$0.5$ & no & 17.4 & 67.8 & \textbf{0.0833} & \textbf{0.8745} & 0.6639 \\
$0.5$ & yes & 24.5 & \underline{82.6} & 0.1072 & 0.8580 & \underline{0.6677} \\
$0.3$ & no & 19.6 & 77.2 & \underline{0.0930} & \underline{0.8735} & \textbf{0.6687} \\
\rowcolor{oursrow}$\mathbf{0.3}$ & \textbf{yes} & 27.1 & \textbf{87.2} & 0.1166 & 0.8519 & 0.6606 \\
\bottomrule
\end{tabularx}
\end{table*}

\paragraph{Localization by individual heads.}
Role Memory reads the reference-attention features of $60$ heads, $12$ in each of the five blocks in $\mathcal S$.
\Cref{fig:perhead} scores each head on its own: it ranks the visible history tokens by the logsumexp feature of that head, keeps as many top-ranked tokens as ReCast masks in the same case, and compares them with the per-chunk segmentation labels by IoU.
The heads differ widely on both backbones.
Their equal-weight average, the w/o readout head variant in \cref{tab:ablation_masking_full}, reaches an IoU of $0.35$ on Causal Forcing and $0.41$ on LongLive, and the readout head, which learns to fuse them, reaches $0.60$ on both.

\section{Subject-to-Video Baseline Settings}
\label{app:additional_s2v}
We select baselines that support zero-shot multi-subject generation and compare all methods under the same evaluation protocol.
VACE~\citep{jiang2025vace} and Phantom~\citep{liu2025phantom} are evaluated with their 1.3B models, the same scale as our generator.
Four 14B models are included as larger-scale references: MAGREF~\citep{deng2025magref}, VACE-14B~\citep{jiang2025vace} (also the teacher of our reference branch, \cref{sec:causal_condition_adaptation}), Phantom-14B~\citep{liu2025phantom}, and SkyReels-A2~\citep{fei2025skyreelsa2}.
The best and second-best marks in \cref{tab:s2v_results} are given within each scale group.
All baselines run with their official code and default sampling settings at $832\times480$ on the same prompts, reference images, and seeds.
VACE (Wan2.1-VACE-1.3B) and VACE-14B (Wan2.1-VACE-14B) use 50 sampling steps, guidance scale $5$, and UniPC with shift $16$; Phantom (Phantom-Wan-1.3B) and Phantom-14B (Phantom-Wan-14B) use 50 steps, image and text guidance scales of $5$ and $7.5$, and UniPC with shift $5$; all four generate and evaluate 81 frames.
MAGREF uses 40 sampling steps, guidance scale $5$, and UniPC with shift $3$; its pipeline generates 81 frames and discards the first four, so 77 frames are evaluated.
SkyReels-A2 (A2-Wan2.1-14B-Preview) uses 50 steps, guidance scale $5$, UniPC with shift $8$, and TeaCache with threshold $0.3$; its official export drops the first 12 frames, so 69 frames, saved at 16\,fps, are evaluated.
Latency is measured in the same way for all methods, including both of our variants: the total time of a case from reference preprocessing to saving the video, excluding model loading, divided by the number of saved frames.

\section{Additional Subject Switching Experiments}
\label{app:additional_switching}
This section recomputes Switch Success under alternative definitions, tests whether the updated conditions alone switch the subject and whether the mask must be kept after the switch, and shows further qualitative results.

\begin{figure*}[!htbp]
\centering
\includegraphics[width=\linewidth]{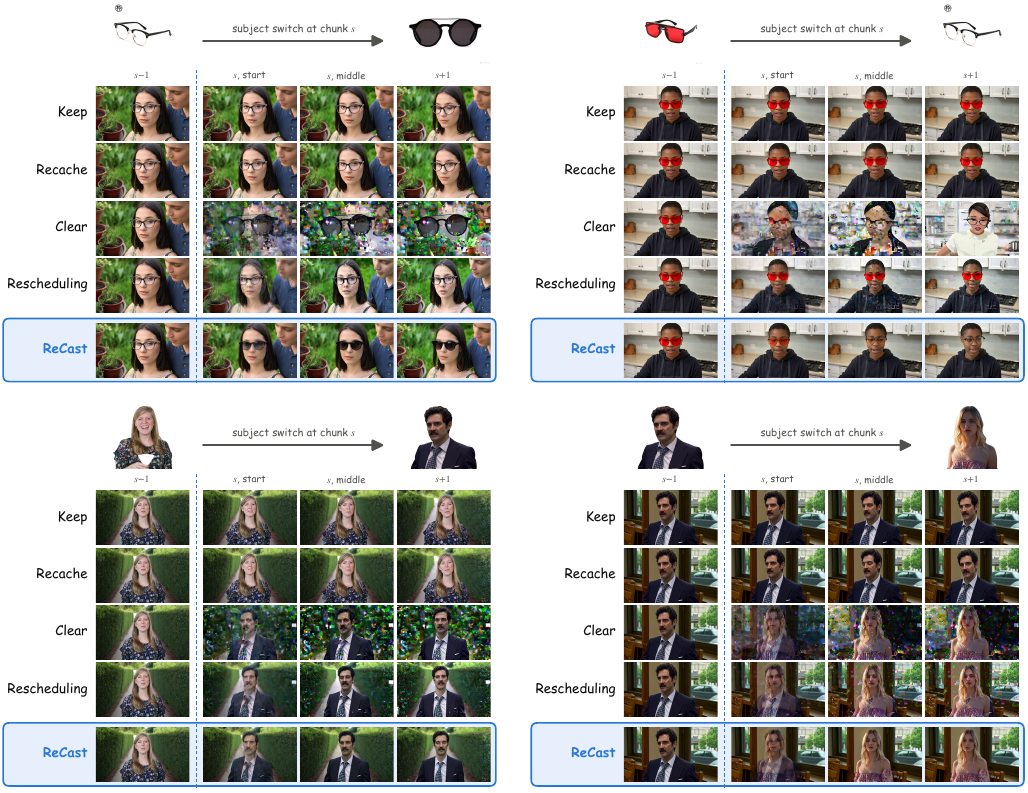}
\caption{\textbf{Additional subject switching results on our Causal Forcing variant.}
Four SwitchBench cases, with the reference updated at chunk $s$ (dashed line); references are shown above each panel.
Keep and Recache retain the original subject, Clear adopts the new one but corrupts the scene with block artifacts, Rescheduling keeps the original glasses in the two glasses cases and leaves colored specks in the two person cases, and ReCast renders the new subject in the previous scene.
Rows follow \cref{fig:qual_main}(b).}
\label{fig:switch_examples}
\end{figure*}

\paragraph{Alternative definitions of Switch Success.}
\label{app:success_variants}
Switch Success depends on one decision rule and one feature space, so we recompute it under two variants on the same videos and subject regions.
\emph{Strict} requires $d_{\mathrm{new}}>d_{\mathrm{old}}$ in each of the three post-switch chunks separately, instead of on their average.
\emph{CLIP} keeps the original rule and replaces the DINO features with CLIP ViT-B/32 features.
As before, a case without a detected subject counts as a failure, and both variants are computed over the same cases.
Finally, we keep the default rule but count all $162$ cases, including those that No switch already passes.

Under the default, Strict, and CLIP definitions in \cref{tab:success_variants}, Clear and ReCast succeed in at least $75\%$ of the cases; Keep, Recache, Random mask, and No switch stay below $14\%$; and Rescheduling lies in between ($49.7$--$73.5\%$).
ReCast is above Clear in five of the six comparisons and ties with it under the default definition on the Causal Forcing variant.
Under Strict, its rate is $83.9\%$ and $82.1\%$ on the LongLive and Causal Forcing variants, respectively, and its per-chunk success is nearly constant: $85.9\%$, $86.6\%$, and $86.6\%$ for chunks $s$, $s+1$, and $s+2$ on the LongLive variant, and $82.8\%$, $84.1\%$, and $84.1\%$ on the Causal Forcing variant.
On all $162$ cases, ReCast reaches $87.7\%$ ($142/162$) and $84.0\%$ ($136/162$), against $80.9\%$ and $84.6\%$ for Clear and $56.8\%$ and $64.2\%$ for Rescheduling, while Keep, Recache, and Random mask stay at or below $16.0\%$. The grouping of strategies is unchanged.

\begin{table}[!htbp]
\centering
\fontsize{8}{10}\selectfont
\setlength{\tabcolsep}{3pt}
\renewcommand{\arraystretch}{1.18}
\definecolor{oursrow}{RGB}{226,237,252}
\definecolor{refgray}{RGB}{120,120,120}
\caption{\textbf{Switch Success (\%) under three definitions.}
Success is the definition used in \cref{tab:switch_fixed}. Strict requires the condition in every post-switch chunk. CLIP replaces DINO with CLIP features.
All rates are over the $149$ (LongLive) and $151$ (Causal Forcing) retained cases (\cref{app:experimental_details}).
These are the cases in which No switch does not meet the default criterion, so its Success and Strict rates are zero by construction and are omitted.}
\label{tab:success_variants}
\begin{tabular}{@{}lcccccc@{}}
\toprule
& \multicolumn{3}{c}{\textbf{LongLive variant}} & \multicolumn{3}{c}{\textbf{Causal Forcing variant}} \\
\cmidrule(lr){2-4}\cmidrule(lr){5-7}
\textbf{Strategy} & Success & Strict & CLIP & Success & Strict & CLIP \\
\midrule
\textcolor{refgray}{No switch} & \textcolor{refgray}{--} & \textcolor{refgray}{--} & \textcolor{refgray}{3.4} & \textcolor{refgray}{--} & \textcolor{refgray}{--} & \textcolor{refgray}{3.3} \\
\midrule
Keep & 1.3 & 0.0 & 5.4 & 2.0 & 1.3 & 4.0 \\
Recache~\citep{yang2025longlive} & 0.0 & 0.0 & 5.4 & 11.3 & 8.6 & 13.9 \\
Clear & 81.2 & 76.5 & 85.2 & 83.4 & 77.5 & 87.4 \\
Rescheduling~\citep{song2026fashionchameleon} & 54.4 & 49.7 & 65.8 & 62.9 & 55.0 & 73.5 \\
Random mask & 0.7 & 0.7 & 6.0 & 4.6 & 2.6 & 6.6 \\
\midrule
\rowcolor{oursrow}\textbf{ReCast} & 87.2 & 83.9 & 92.6 & 83.4 & 82.1 & 92.1 \\
\bottomrule
\end{tabular}
\end{table}

\paragraph{Updated conditions.}
To test whether the updated conditions alone can switch the subject, we also run Keep with only the prompt or only the reference image updated.
On the Causal Forcing variant, its Switch Success is $1.3\%$ with only the prompt updated, $0.7\%$ with only the reference updated, and $2.0\%$ with both updated; on the LongLive variant, it is $1.3\%$, $0.0\%$, and $1.3\%$.
With the pre-switch cache kept, Switch Success thus stays at or below $2.0\%$ under all three update settings on both backbones.

\paragraph{Persistent masking.}
MHR keeps the old subject masked in every chunk after the switch (\cref{sec:mhr}).
We compare this with lifting the mask after the switching chunk, and continue generation for eight chunks from the switching chunk onward (\cref{tab:persist_long}).
With persistent masking, the per-chunk Switch Success stays between $82.8\%$ and $84.8\%$ on the Causal Forcing variant and between $84.6\%$ and $86.6\%$ on the LongLive variant.
When the mask is lifted, it is lower in every later chunk, by $4.6$--$8.6$ points on Causal Forcing and by $0.7$--$3.4$ points on LongLive.

\begin{table}[!htbp]
\centering
\fontsize{8}{10}\selectfont
\setlength{\tabcolsep}{2pt}
\renewcommand{\arraystretch}{1.18}
\definecolor{oursrow}{RGB}{226,237,252}
\caption{\textbf{Per-chunk Switch Success (\%) after the switch, with and without persistent masking.}
Columns are the chunks $s$ to $s{+}7$, where $s$ is the switching chunk. The two rows of each variant share chunk $s$.
A chunk counts as a success when its subject is closer to the new reference than to the original one.}
\label{tab:persist_long}
\begin{tabular}{@{}lcccccccc@{}}
\toprule
\textbf{After chunk $s$} & $s$ & $s{+}1$ & $s{+}2$ & $s{+}3$ & $s{+}4$ & $s{+}5$ & $s{+}6$ & $s{+}7$ \\
\midrule
\multicolumn{9}{@{}l}{\textit{Causal Forcing variant}} \\
Mask lifted & 82.8 & 76.8 & 76.8 & 77.5 & 78.8 & 76.8 & 76.2 & 77.5 \\
\rowcolor{oursrow}\textbf{Mask kept (ReCast)} & 82.8 & 84.1 & 84.1 & 83.4 & 83.4 & 84.1 & 84.8 & 83.4 \\
\midrule
\multicolumn{9}{@{}l}{\textit{LongLive variant}} \\
Mask lifted & 85.9 & 85.2 & 85.2 & 85.9 & 83.2 & 83.2 & 83.2 & 83.2 \\
\rowcolor{oursrow}\textbf{Mask kept (ReCast)} & 85.9 & 86.6 & 86.6 & 86.6 & 84.6 & 85.9 & 86.6 & 86.6 \\
\bottomrule
\end{tabular}
\end{table}
\paragraph{Qualitative results.}
\Cref{fig:switch_examples} shows four further SwitchBench cases on the Causal Forcing variant, two glasses cases and two person cases.

\begin{figure*}[!htbp]
\centering
\includegraphics[width=\linewidth]{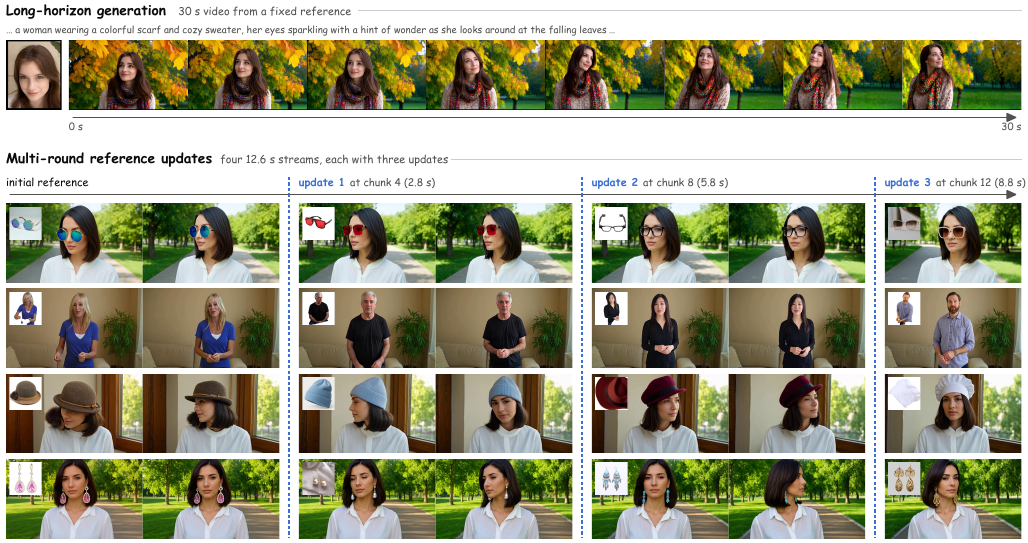}
\caption{\textbf{Extrapolation to long videos and multi-round switching.}
All examples are generated by our LongLive variant.
Top: a 30\,s video from a fixed reference.
Bottom: four $12.6$\,s streams with glasses, persons, hats, and earrings; the reference shown as an inset in the first frame of each round replaces the previous one at chunks $4$, $8$, and $12$.
The readout head is trained only on rollouts with at most one reference update, yet in each of the four streams ReCast adopts every new reference while the scene is preserved.}
\label{fig:teaser}
\end{figure*}

\section{Extrapolation to Long Videos and Multi-Round Switching}
\label{app:extrapolation}
\Cref{fig:teaser} applies ReCast beyond the setting of SwitchBench, which evaluates a single switch over three chunks.
All examples are generated by our LongLive variant: the top row shows a 30\,s video that the same generator produces from a fixed reference without additional training, and the bottom rows show four $12.6$\,s streams, each with three successive reference updates.

\paragraph{Multi-round switching.}
Each stream has $17$ chunks ($201$ frames, $12.6$\,s). At chunks $4$, $8$, and $12$, the reference and the prompt are replaced by those of the next subject.
Each update follows \cref{sec:mhr}: MHR masks the tokens that Role Memory marks for the reference being replaced, and the tokens masked at earlier updates stay masked.
The readout head is trained only on rollouts with at most one reference update (\cref{app:experimental_details}), so the second and third switches of a stream are never seen during training.

\section{User Study}
\label{app:user_study}
Switch Success is a relative criterion: it checks that the generated subject is closer to the new reference than to the original one.
To compare it with human judgment, we conduct a blind user study on SwitchBench.
We sample 20 cases, stratified by subject category, from the cases retained on both backbones (\cref{app:experimental_details}), and compare Keep, Clear, Rescheduling, and ReCast on each backbone, giving 160 clips.
Each clip covers the two chunks before the switch and the three chunks after it on which Switch Success is computed.
Raters watch one clip at a time, in random order and without method names, next to the original and new references, which are labeled A and B in random order.
For each clip, they answer two questions: (Q1) which of the two references the replaced subject resembles more after the switch, and (Q2) whether everything other than the replaced subject stays consistent across the switch.
Ten raters take part, five per backbone, so each clip receives five ratings, 800 in total.
Four No-switch clips per backbone are mixed in as attention checks. A rater who chooses the new reference in two or more of them is excluded, and all ten raters pass.

Switch Success gives one decision per clip, so we compare it with the majority answer to Q1, which asks for the same relative decision.
The two agree on 142 of the 160 clips ($88.8\%$, Cohen's $\kappa=0.75$). In 13 of the 18 other clips, the raters choose the new reference while Switch Success does not count a switch.
\Cref{tab:user_study} reports the share of ratings per strategy.
ReCast is the only strategy that most ratings find both switched and consistent, with $82\%$ and $87\%$ on the LongLive and Causal Forcing variants, against at most $34\%$ for any baseline.
Fleiss' $\kappa$ among raters is $0.63$ and $0.72$ for Q1 and $0.80$ and $0.52$ for Q2 on the two variants.

\begin{table}[!htbp]
\centering
\fontsize{8}{10}\selectfont
\setlength{\tabcolsep}{2.7pt}
\renewcommand{\arraystretch}{1.18}
\definecolor{oursrow}{RGB}{226,237,252}
\caption{\textbf{User study.}
Ten raters give 800 ratings on 160 clips, 100 per strategy and backbone (20 clips, five raters each).
Each entry is the percentage of ratings that choose the new reference in Q1 (Switch), answer yes in Q2 (Context), and do both (Both).}
\label{tab:user_study}
\begin{tabular}{@{}lcccccc@{}}
\toprule
& \multicolumn{3}{c}{\textbf{LongLive variant}} & \multicolumn{3}{c}{\textbf{Causal Forcing variant}} \\
\cmidrule(lr){2-4}\cmidrule(lr){5-7}
\textbf{Strategy} & Switch\,$\uparrow$ & Context\,$\uparrow$ & Both\,$\uparrow$ & Switch\,$\uparrow$ & Context\,$\uparrow$ & Both\,$\uparrow$ \\
\midrule
Keep & 2 & 97 & 2 & 3 & 94 & 3 \\
Clear & 93 & 2 & 2 & 91 & 15 & 15 \\
Rescheduling & 75 & 37 & 27 & 66 & 45 & 34 \\
\midrule
\rowcolor{oursrow}\textbf{ReCast} & 91 & 88 & 82 & 98 & 89 & 87 \\
\bottomrule
\end{tabular}
\end{table}
\FloatBarrier

\FloatBarrier

\end{document}